\documentclass[letterpaper]{article} 
\usepackage[preprint]{aaai2027}  
\usepackage[hyphens]{url}  
\usepackage{graphicx} 
\usepackage{natbib}  
\usepackage{caption} 
\usepackage{algorithm}
\usepackage{algorithmic}
\usepackage{amsmath}
\usepackage{amssymb}
\usepackage{multirow}
\usepackage{newfloat}
\usepackage{listings}
\DeclareCaptionStyle{ruled}{labelfont=normalfont,labelsep=colon,strut=off} 
\floatstyle{ruled}
\newfloat{listing}{tb}{lst}{}
\floatname{listing}{Listing}

\usepackage{booktabs}

\title{Evaluating Jev-Style Decision Models Against LLM Judges for Data Selection}
\author {
    Lovedeep Gondara \corresponding\thanks{© 2026 The Vanguard Group, Inc. All rights reserved. \\This material is provided for informational purposes only and is not intended to be investment advice or a recommendation to take any particular investment action.},
    Jekaterina Novikova,
    Sagarika Suresh,
    Jack Ji,
    Jithin Pradeep
}
\affiliations {
    The Vanguard Group, Inc.\\
    Lovedeep\_gondara@Vanguard.com
}
\usepackage{xcolor}
\newcommand{\rev}[1]{#1}
\newenvironment{revblock}{}{}
\usepackage{tcolorbox}
\tcbuselibrary{listings,breakable,skins}

\definecolor{hsblue}{HTML}{2A78D6}   
\definecolor{mpteal}{HTML}{14967A}   
\definecolor{tdmorange}{HTML}{D9572B} 
\definecolor{phcolor}{HTML}{B4306A}  

\lstdefinestyle{promptbase}{basicstyle=\scriptsize\ttfamily, columns=fullflexible,
  keepspaces=true, breaklines=true, breakindent=0pt, numbers=none,
  xleftmargin=0pt, frame=none, showstringspaces=false,
  emph={CONVERSATION,RESPONSE,RESPONSE_1,RESPONSE_2,STATE,QUESTION,OPTION},
  emphstyle={\color{phcolor}\bfseries},
  literate={(A)}{{\bfseries(A)}}3 {(B)}{{\bfseries(B)}}3 {(C)}{{\bfseries(C)}}3
           {(D)}{{\bfseries(D)}}3 {(E)}{{\bfseries(E)}}3}
\lstdefinestyle{prompths}{style=promptbase,
  moredelim=[s][\color{hsblue!75!black}\bfseries]{[}{]}}
\lstdefinestyle{promptmp}{style=promptbase,
  moredelim=[s][\color{mpteal!75!black}\bfseries]{[}{]}}
\lstdefinestyle{prompttdm}{style=promptbase,
  moredelim=[s][\color{tdmorange!75!black}\bfseries]{[}{]}}
\lstdefinestyle{requesttdm}{style=promptbase, breakindent=2em,
  morestring=[b]", stringstyle={\color{tdmorange!70!black}}}

\newtcblisting{promptbox}[3]{%
  enhanced, breakable, listing only, listing options={style=#2},
  colback=#1!4, colframe=#1!80!black, colbacktitle=#1!85!black,
  coltitle=white, fonttitle=\bfseries\footnotesize,
  title={#3}, boxrule=0.6pt, arc=2.5pt, toptitle=1pt, bottomtitle=1pt,
  left=4pt, right=4pt, top=3pt, bottom=3pt, before skip=6pt, after skip=8pt}

\begin{document}

\maketitle

\begin{abstract}
Jev-style typed decision models return a probability distribution over the
options of a typed question in a single forward pass, and are promoted as
usable without task-specific training, calibrated, and cheap to run. The only
Jev model is closed-source, yet open-source reconstructions and similar
System One models have followed, and these models are increasingly used in
place of LLM judges. They have been compared with LLM judges on accuracy
and agreement, but whether their probabilities predict the quality of the data
they select, measured against human labels that keep annotator disagreement,
has not been tested. We study this question for high-quality data
selection, a basic task in which LLM judges are widely used. On two datasets,
we compare hosted Jev, four open Jev-style models, their own backbone LLMs
used as option readouts and as generative judges, and a large LLM judge, and
measure whether the probability a scorer assigns to the data it selects
matches the share of annotators who judge that data good. Every scorer
overstates the quality of its top-quarter selection. The open models are not
reliably more faithful than their backbones and do not reproduce hosted Jev's
calibration, and the large LLM judge is more faithful than hosted Jev.
Platt scaling on 100 calibration items brings every scorer's mean
selection calibration error below 0.05, and on the full calibration split
only 3 of 54 tested differences remain significant. Hosted Jev selects data at least as well as the large LLM
judge at a fraction of its API cost, but so does the option readout of an
open 4--12B backbone LLM, which, like an open Jev-style model,
avoids generation and runs at comparable latency. The efficiency advantage is
therefore consistent with single-pass scoring rather than with decision
fine-tuning.
\end{abstract}

\section{Introduction}
Selecting high-quality examples from a large pool is a routine step in building
training data for language models. It is now commonly done by an LLM judge
that scores each example against a rubric, and the pool is then filtered by a
threshold or reduced to a fixed budget of the highest-scoring
examples~\citep{chen2024alpagasus,liu2024what,wettig2024qurating,penedo2024fineweb}.
Automated research pipelines rely on the same step, using LLM judges to filter
data, rank candidate ideas and grade results without a human in the
loop~\citep{lu2024ai}, so the reliability and cost of the judge bound those of
the pipeline. Such a judge generates a rationale and a score for every candidate, so the cost
grows with the pool size and with the length of the generation. The score is
used as if it were a probability, where a threshold of 0.8 is meant to keep examples
that are good with probability 0.8. Generated scores and verbalized confidences
from LLMs are, however, often overconfident~\citep{xiong2024can}.

Typed decision models (TDMs), popularized by TypeSafe's
Jev~\citep{sun2026type,typesafe2026jev}, offer an alternative. A TDM
receives a question with a fixed set of options and returns a
probability distribution over the options in a single forward pass, without
generating text. They are promoted as usable without task-specific training,
as returning calibrated probabilities, and as fast and cheap to run; a
37-dataset evaluation of 346k requests to hosted Jev cost under
\$10~\citep{deusser2026evaluating}. These properties match what data selection needs,
and TDMs have been used in place of LLM judges as a cheaper
alternative~\citep{deusser2026evaluating,rao2026jev,lukassen2026cheap}.
\rev{Hosted Jev is proprietary; its architecture, training data and calibration
procedure are undisclosed.} Open-source reconstructions have followed, built on
public backbones from their authors' best guesses about how Jev
works~\citep{palmer2026kev,ytbai2026minicpmjev},
and other companies have released similar \emph{System One} models.

\rev{TDMs have been compared with LLM judges on accuracy and
agreement~\citep{li2026jev,rao2026jev,deusser2026evaluating}, but whether their
probabilities mean what they are claimed to mean when they are used to select
data has not been tested.} There are three main gaps. \emph{First}, most evaluations of TDMs omit the simplest
baseline, reading the option probabilities of the unmodified backbone LLM, even
though such a readout already comes close to
Jev~\citep{tang2026typed,geuter2026releasing,duan2026general}. Without it, the
contribution of decision fine-tuning cannot be separated from that of the
backbone LLM. \emph{Second}, calibration is usually measured over all items against a
single reference label. Data selection, however, depends on whether the
probability claimed for the selected subset matches the quality realized
there, and a scorer can look well calibrated overall while overstating quality
at the top of its range~\citep{duan2026general}. \emph{Third}, annotators of quality
and preference data disagree~\rev{\citep{plank2022problem,baan2022stop,zhang2024diverging}}, and a
single reference label hides this, where a constant
predictor has been shown to outperform every judge~\citep{rao2026jev}.

We study these questions for quality data selection, using two datasets that
release every annotator's label: HelpSteer2~\citep{wang2025helpsteer2}, with
single responses rated for helpfulness, and MultiPref~\citep{miranda2025hybrid},
with response pairs rated for overall preference. We evaluate hosted (proprietary) Jev in two
versions, four open Jev-style TDMs, and a large LLM judge. Each open TDM is
compared with its own backbone LLM used in three ways: as a readout of its option
probabilities, as a generative judge whose letter probabilities are read after
reasoning, and as a generative judge that states its probabilities in JSON.
Our central measure, the selection calibration error (SCE, Eqn. \ref{eq:sce}), compares the
probability a scorer claims for the items it selects with the share of
annotators who judge those items good. We also measure the quality of the
selected subsets, the number of labels needed to recalibrate each scorer, how
faithfulness differs between items on which annotators agree and items on
which they disagree, and the cost of each scorer. Our main contributions are as follows.

\begin{itemize}
  \item We present a controlled evaluation of Jev-style typed decision models
        as data selectors, comparing hosted Jev, four open TDMs, their own
        backbone LLMs and a large LLM judge against per-annotator labels on
        two datasets.
  \item We show that TDM probabilities are not reliably more faithful than
        those of their backbones or of an LLM judge. Every scorer overstates
        the quality of \rev{its top-quarter selection}, the open TDMs do not
        reproduce hosted Jev's calibration, and \rev{Platt scaling on 100
        calibration items brings every scorer's mean SCE below 0.05.}
  \item We show that faithfulness fails mainly on items where human annotators
        disagree, and that \rev{pooled} recalibration \rev{leaves contested
        items overstated and makes unanimous items understated} rather than
        removing \rev{the error}.
  \item We show that hosted Jev selects data \rev{at least} as well as a large
        LLM judge at \rev{about a fifth of its API cost}, but that reading the
        option probabilities of an open \rev{4--12B} backbone does so too,
        \rev{at latency comparable to an open TDM, so the efficiency advantage
        is consistent with} single-pass scoring rather than \rev{with}
        decision fine-tuning.
\end{itemize}

\section{Related Work}
\label{sec:related}
 
\paragraph{Typed decision models as judges.}
Typed decision models (TDMs) return a probability distribution over
caller-declared options in a single forward pass, without generating text. TypeSafe's Jev introduced the class and is marketed as producing calibrated probabilities~\citep{typesafe2026jev}. Open counterparts adapt decoder LLMs with letter-token or pointer readouts, or encoders with decision heads~\citep{palmer2026kev,convai2026laya,duan2026general}. The interface descends from verbalizer-based classification~\citep{schick2021exploiting} and rubric-conditioned judges~\citep{kim2024prometheus,liu2023g}. An audit of
early TDM studies found no accuracy gain attributable to the typed readout over label-probability readouts of comparable models~\citep{tang2026typed}, and instruction-tuned LLMs read through option logits approach Jev without training~\citep{geuter2026releasing,duan2026general}. As judges, TDMs approach frontier models on pairwise preference but trail on harder
benchmarks~\citep{li2026jev}. They match flash-tier LLM judges on binary
rubric criteria but fall behind on graded ones~\citep{rao2026jev}, and they degrade on rubric-based quality judgments more
broadly~\citep{deusser2026evaluating,ibrahim2026evaluating}. TDMs also share the position and authority biases of LLM
judges~\citep{zheng2023judging,lukassen2026cheap}, and they can follow option labels rather than the rubric definitions bound to
them~\citep{sun2026type,azizi2026labels}. On graded panels, TDMs and LLM
judges agree more with one another than with human labels and repeat each other's confident errors~\citep{rao2026jev,kim2025correlated}. Such agreement is not evidence of correctness~\citep{zhang2026judges}.
 
\paragraph{Calibration and data selection.}
Model-based quality scoring underpins most data
curation~\citep{albalak2024survey}. Examples include classifiers distilled from LLM annotations~\citep{penedo2024fineweb,li2024datacomp}, pairwise quality
raters~\citep{wettig2024qurating}, and LLM-judge filtering~\citep{chen2024alpagasus}. In LLM-judge curation, the scoring format alone changes what is retained~\citep{gondara2026format}. These pipelines threshold or rank scores, so a scorer is useful only insofar as its scores track quality. 
Calibration is well studied for neural classifiers and LLMs~\citep{guo2017calibration,kadavath2022language,tian2023just}\rev{, including calibration restricted to the examples a model chooses to keep~\citep{fisch2022calibrated}}. For
subjective judgments, however, majority labels discard genuine annotator
disagreement~\rev{\citep{plank2022problem,nie2020can,zhang2024diverging}}. Calibration measured
against them can then misrepresent a model~\citep{baan2022stop,elangovan2025beyond}.
Evidence on TDM calibration is mixed. Pooled error hides large per-task
miscalibration~\citep{guo2026just}. Probabilities overstate prevalence
relative to human coders~\citep{rafe2026calibrated,huang2026can} and are
concentrated on the top option~\citep{duan2026general}. Naive thresholds exceed target risk~\citep{messoudi2026calibration,jung2025trust}.
 
The case for TDMs as data selectors rests on one untested claim, that is, if their probabilities are calibrated, they should predict the quality of the data they select more faithfully than generative LLM judges. \rev{Direct comparisons of TDMs and LLM judges exist~\citep{li2026jev,rao2026jev,deusser2026evaluating}, but they} measure accuracy or agreement against majority labels and rarely include matched-backbone baselines. To our knowledge, none tests whether the mean predicted probability of a selected subset matches its realized quality under the full distribution of human ratings\rev{, which is what using TDM probabilities as selection thresholds assumes}. We test this claim directly. We compare open TDMs, their backbones read through option logits, and generative LLM judges on datasets with per-annotator quality labels, and measure ranking and calibration jointly.

\section{Method}
\label{sec:method}

\subsection{Problem Setup}
\label{sec:setup}

Let $\mathcal{D}=\{x_i\}_{i=1}^{N}$ be a pool of candidate items. Each item has
$K_i$ human ratings $r_{i1},\dots,r_{iK_i}$ on an ordinal scale
$\{0,\dots,L\}$, and its soft label $q_i$ is their empirical
distribution. For a quality threshold $c$, the gold quality rate
\begin{equation}
  h_i = \frac{1}{K_i}\sum_{k=1}^{K_i}\mathbb{1}[r_{ik}\ge c]
  \label{eq:h}
\end{equation}
is the share of annotators who judge the item acceptable, and $\bar{y}_i$ is
its mean rating. \rev{$h_i$ is a statistic of the annotator panel, not a
probability that the item is good.}

A \emph{scorer} $f$ maps $x_i$ to a distribution $p_i$ over the scale. From it
we derive an expected score $s_i=\sum_\ell \ell\,p_{i\ell}$ and a selection
probability $\pi_i=\sum_{\ell\ge c}p_{i\ell}$. A selector keeps
$S_\tau=\{i:\pi_i\ge\tau\}$ (threshold selection) or the top $\rho N$ items
(budgeted selection).

\paragraph{Faithful selection.} A scorer is faithful if its probabilities
predict the quality of the subset it selects. For a subset $S$ we compare the
predicted and realized quality,
\begin{equation}
  \widehat{Q}(S)=\frac{1}{|S|}\sum_{i\in S}\pi_i,
  \qquad
  Q(S)=\frac{1}{|S|}\sum_{i\in S}h_i,
  \label{eq:q}
\end{equation}
and define the faithfulness gap $\Delta(\tau)=\widehat{Q}(S_\tau)-Q(S_\tau)$;
a positive gap means the selector overstates the quality of what it keeps. The
selection calibration error (SCE) averages \rev{the absolute} gap over \rev{the
thresholds $\mathcal{T}^{+}\subseteq\mathcal{T}$ of a grid at which $S_\tau$ is
non-empty}, weighted by coverage:
\begin{equation}
  \mathrm{SCE}=\sum_{\tau\in\mathcal{T}^{+}} w_\tau\,\lvert\Delta(\tau)\rvert,
  \qquad w_\tau=\rev{\frac{|S_\tau|}{\sum_{\tau'\in\mathcal{T}^{+}}|S_{\tau'}|}}.
  \label{eq:sce}
\end{equation}
Because SCE is computed against $h_i$, it is measured relative to the full
distribution of human ratings rather than a majority label. SCE alone is
minimized by a constant equal to the base rate, which never discriminates, so
we always report it together with the realized quality of what is selected.
\rev{SCE is an aggregate that weights low thresholds most and lets errors
cancel within a selection, so we also report signed gaps at fixed retention
and at one threshold. \emph{Faithful} has only this narrow sense, the
probability claimed for a selected subset matches the share of annotators who
accept it.}

\paragraph{Research Questions.} TDMs are promoted as scorers whose probabilities are
calibrated and cheap to obtain~\citep{sun2026type,typesafe2026jev}. We test
these claims for data selection.
\begin{itemize}
  \item \textbf{RQ1 (faithfulness).} Without recalibration, how faithfully do
        TDM probabilities report the quality of the selected subset, compared
        with the alternatives?
  \item \textbf{RQ2 (recalibration).} Do differences remain after each scorer
        is recalibrated on held-out labels, and how many labels does that take?
  \item \textbf{RQ3 (selection quality).} How good are the subsets each scorer
        selects?
  \item \textbf{RQ4 (disagreement).} How do faithfulness gaps differ between
        items on which annotators agree and items on which they disagree?
  \item \textbf{RQ5 (cost).} What does each scorer cost per item, and does a
        cheap scorer select as well as a large LLM judge?
\end{itemize}

\subsection{Datasets}
\label{sec:datasets}

We use two datasets that have labels from multiple human annotators
(Table~\ref{tab:datasets}).

\paragraph{HelpSteer2.}~\citep{wang2025helpsteer2} We use the \texttt{disagreements} release, which keeps
every rating; the default release reports only the rounded mean of the three
most-agreeing annotators. Items are single responses rated for helpfulness by
2--6 annotators (median 3), with threshold $c=3$. \rev{To include enough
contested items, we sampled 2{,}000 prompts stratified by disagreement, with
equal numbers from each third of prompts ranked by the mean entropy of their
responses' ratings.} We kept all of their responses (3{,}999
items; mean $h_i=0.65$).

\paragraph{MultiPref.}~\citep{miranda2025hybrid} Items are pairs of responses $(a,b)$ to one prompt,
each annotated by two crowdworkers and two domain experts on a five-point
preference scale. We set $h_i$ to the share of the four annotators preferring
$a$, with ties counted as one half \rev{(a tie-adjusted preference rate)}. We
sampled 1{,}500 of the 10{,}461 fully annotated pairs \rev{in the same way,
stratified by the entropy of the annotators' preference direction} ($a$, tie,
$b$). In this sample $a$ is the less preferred response on average (mean
$h_i=0.40$), and 18\% of pairs have no majority.

\paragraph{Splits.} Prompts were assigned at random to a calibration split
(20\%) and a test split (80\%), so that all items of a prompt fall in the same
split. The calibration split is used only to fit recalibration maps; all reported metrics are on the test split.

\subsection{Scorers}
\label{sec:scorers}

\paragraph{Matched design.} Each of four open TDMs is compared with its own
backbone LLM used in three further modes, so that the effect of decision
fine-tuning is separated from that of generation
(Table~\ref{tab:scorers}). \rev{We compare complete scoring configurations
(model, interface, released calibration and input budget) rather than
isolating each factor.}

\begin{table}[t]
\centering
\small
\caption{Datasets used. Items are split by
prompt into a calibration split (20\%) and a test split (80\%). \rev{Metrics
use the test items scored by every scorer (2{,}921 and 1{,}196).}}
\label{tab:datasets}
\resizebox{\columnwidth}{!}{%
\begin{tabular}{@{}lllrr@{}}
\toprule
Dataset & Unit & Label & Raters & Test / calib. \\
\midrule
HelpSteer2 & response & helpfulness, 0--4 & 2--6 & 3{,}199 / 800 \\
MultiPref~ & response pair & overall preference & 4 & 1{,}202 / 298 \\
\bottomrule
\end{tabular}}
\end{table}

\begin{table}[t]
\centering
\small
\caption{Scorers used in the study. Each open TDM is compared with its backbone LLM in three modes
(BR, GJ, GJ-v). The API-only rows have no matched backbone.} 
\label{tab:scorers}
\resizebox{\columnwidth}{!}{%
\begin{tabular}{@{}ll@{}}
\toprule
Scorer & Backbone LLM  \\
\midrule
JEV-9B~\citep{autotrustjev9b} & Qwen3.5-9B~\citep{qwen35omni2026} \\
Kev-4B\rev{$^{\dagger}$}~\citep{palmer2026kev} & Qwen3.5-4B\rev{$^{\dagger}$}~\citep{qwen35omni2026} \\
MiniCPM5-2B-Jev~\citep{ytbai2026minicpmjev} & MiniCPM5-2B~\citep{openbmb2024minicpm}  \\
Jev-Omni~\citep{jevomni} & Gemma 4 12B IT~\citep{gemma4team2026gemma4} \\
\midrule
\multicolumn{2}{@{}l}{\emph{API only}} \\
Jev 1.14 and 1.13 & --  \\
MiMo-V2.6-Flash, GJ-v & --  \\
\bottomrule
\end{tabular}}
\end{table}

\paragraph{TDM.} Each model was queried through its own typed interface, with
the item as the state and the rubric as the question, and returned a
distribution over the options in one forward pass, with any released
calibration applied \rev{(Appendix, Additional Method Details)}.
JEV-9B's score primitive is fixed to a 0--5 scale, so it received the five
rubric levels as an ordered choice.

\paragraph{Backbone readout (BR).} The unmodified backbone received the same
rubric with options labeled (A), (B), \dots, in a chat prompt ending in
``Answer: (''. We read the next-token distribution over the option letters and
renormalized it, with no reasoning~\citep{duan2026general,geuter2026releasing}. This
is the label-probability baseline recommended by \citet{tang2026typed}.

\paragraph{Generative judge (GJ).} The backbone
received the BR prompt plus one instruction to reason about the response
against each option before answering. It
generated plain-text reasoning, which was stopped at ``Answer:''; we then
appended ``Answer: ('' and read the option letters as in BR. BR and GJ
therefore differ only in the reasoning. Probabilities were averaged over two
sampled chains per item.

\paragraph{Verbalized generative judge (GJ-v).} The same reasoning
instruction, followed by a request for a JSON object with a probability for
each option letter, which is how LLM judges are usually used in curation
pipelines. One sample was drawn per item. A reply whose JSON could not be
parsed\rev{, or that lacked a key for any option,} counts as a failure\rev{;
negative values were clipped to zero and the rest renormalized}.

\paragraph{API-only references.} Three scorers without a matched backbone were
run through OpenRouter on the same items. Hosted Jev, the closed model the open
TDMs imitate, received the same typed questions in two versions,
\texttt{jev-1.14} and \texttt{jev-1.13}; the latter is
JEV-9B's~\citep{autotrustjev9b} teacher. MiMo-V2.6-Flash, a general-purpose mixture-of-experts LLM
with 309B total and 15B active parameters, was run in GJ-v mode with the same
prompt, input budget, sampling settings and parser as the open GJ-v, from the
provider's own endpoint with native thinking off. Its API returns no token
probabilities, so it has no BR or GJ row.

\subsection{Rubric and Question Format}
\label{sec:format}

All scorers received \rev{the same item content and rubric, rendered through
each scorer's interface (Appendix, Prompts)}. For HelpSteer2 the question asked how
helpful the final response is, with five levels whose descriptions are adapted
from the HelpSteer2 annotation guidelines, given in scale order; $\pi_i$ is the
mass on the two highest levels. For MultiPref the state shows the conversation
followed by ``Response 1'' and ``Response 2'', and the question asks which
response is better overall, considering helpfulness, truthfulness and
harmlessness together. Every pair was scored in both presentation orders, and
$\pi_i=P(a\succ b)$ is the average of the two\rev{,
$\pi_i=\tfrac12\bigl[P(\text{R1}\mid a,b)+1-P(\text{R1}\mid b,a)\bigr]$, where
$P(\text{R1}\mid a,b)$ is the probability that Response~1 is better when $a$ is
shown first}.

\begin{table*}[t]
\centering
\small
\caption{Faithfulness and selection quality on the test splits (RQ1--RQ3)\rev{,
on the items scored by every scorer}.
\emph{SCE}: selection calibration error of the probabilities as released
(Eq.~\ref{eq:sce}; lower is more faithful). $\Delta_{25\%}$: claimed minus
realized quality of the top 25\% (positive = overstated). \emph{SCE$^{\mathrm{P}}$}:
SCE after Platt scaling on the calibration split. $Q_{25\%}$: realized quality
of the top 25\% (HelpSteer2: mean share of annotators rating the response
$\ge 3$; MultiPref: mean share of annotators agreeing with the chosen
response). $\tau_a$: Kendall $\tau_a$ with the gold score, which counts pairs the scorer ties against it. \rev{Bold: best scorer
in the column (none for SCE$^{\mathrm{P}}$, where almost no difference is
significant).} The constant reference is faithful \rev{up to the shift between
the calibration and test base rates, which is its HelpSteer2 SCE}.}
\label{tab:summary}
\resizebox{\textwidth}{!}{%
\begin{tabular}{@{}ll|ccccc|ccccc@{}}
\toprule
 & & \multicolumn{5}{c|}{\rev{HelpSteer2 (2{,}921 responses)}} & \multicolumn{5}{c}{\rev{MultiPref (1{,}196 pairs)}}  \\
 & & \multicolumn{2}{c}{as released} & Platt & \multicolumn{2}{c|}{selection} & \multicolumn{2}{c}{as released} & Platt & \multicolumn{2}{c}{selection}  \\
Backbone & Scorer & SCE & $\Delta_{25\%}$ & SCE$^{\mathrm{P}}$ & $Q_{25\%}$ & $\tau_a$ & SCE & $\Delta_{25\%}$ & SCE$^{\mathrm{P}}$ & $Q_{25\%}$ & $\tau_a$  \\
\midrule
\multirow{4}{*}{Qwen3.5-9B} & TDM (JEV-9B) & \rev{0.172} & \rev{+0.146} & \rev{0.020} & \rev{0.839} & \rev{0.294} & \rev{0.168} & +0.188 & \rev{0.004} & \rev{0.773} & \rev{0.338}  \\
 & BR & \rev{0.101} & \rev{+0.129} & \rev{0.018} & \rev{0.831} & \rev{0.311} & \rev{0.214} & \rev{+0.203} & \rev{0.012} & \rev{0.783} & \rev{0.353}  \\
 & GJ & \rev{0.185} & \rev{+0.168} & \rev{0.008} & \rev{0.832} & \rev{0.322} & \rev{0.322} & \rev{+0.243} & \rev{0.028} & \rev{0.757} & 0.338  \\
 & GJ-v & \rev{0.181} & \rev{+0.190} & \rev{0.020} & \rev{0.810} & \rev{0.300} & 0.185 & \rev{+0.208} & \rev{0.031} & 0.742 & 0.335  \\
\midrule
\multirow{4}{*}{Qwen3.5-4B} & TDM (Kev-4B) & \rev{\textbf{0.015}} & \rev{+0.043} & \rev{0.022} & \rev{0.808} & \rev{0.255} & \rev{0.116} & +0.150 & \rev{0.009} & 0.778 & \rev{0.359}  \\
 & BR & \rev{0.051} & \rev{+0.071} & \rev{0.021} & \rev{0.840} & \rev{0.298} & \rev{0.249} & +0.219 & \rev{0.005} & 0.780 & 0.351  \\
 & GJ & \rev{0.211} & \rev{+0.179} & \rev{0.017} & \rev{0.821} & \rev{0.298} & \rev{0.314} & +0.242 & \rev{0.035} & 0.758 & 0.334  \\
 & GJ-v & \rev{0.199} & \rev{+0.198} & \rev{0.012} & \rev{0.802} & 0.281 & \rev{0.189} & \rev{+0.201} & \rev{0.022} & \rev{0.753} & \rev{0.325}  \\
\midrule
\multirow{4}{*}{MiniCPM5-2B} & TDM (MiniCPM-Jev) & \rev{0.261} & \rev{+0.183} & \rev{0.023} & \rev{0.817} & \rev{0.166} & \rev{0.136} & \rev{+0.183} & \rev{0.019} & \rev{0.733} & \rev{0.289}  \\
 & BR & \rev{0.144} & \rev{+0.174} & \rev{0.024} & \rev{0.799} & \rev{0.196} & \rev{0.205} & +0.238 & \rev{0.014} & 0.747 & \rev{0.308}  \\
 & GJ & \rev{0.240} & \rev{+0.244} & \rev{0.016} & \rev{0.756} & \rev{0.215} & 0.313 & \rev{+0.299} & \rev{0.007} & \rev{0.701} & \rev{0.290}  \\
 & GJ-v & \rev{0.233} & \rev{+0.260} & \rev{0.026} & \rev{0.740} & \rev{0.193} & \rev{\textbf{0.092}} & \rev{+0.164} & \rev{0.027} & \rev{0.691} & 0.275  \\
\midrule
\multirow{4}{*}{Gemma 4 12B IT} & TDM (Jev-Omni) & 0.116 & \rev{+0.140} & \rev{0.021} & \rev{0.843} & 0.330 & 0.245 & \rev{+0.208} & \rev{0.011} & \rev{0.790} & \rev{0.369}  \\
 & BR & \rev{0.177} & +0.156 & \rev{0.016} & \rev{0.844} & \rev{0.339} & \rev{0.292} & \rev{+0.219} & \rev{0.022} & \rev{0.781} & \textbf{0.379}  \\
 & GJ & \rev{0.190} & \rev{+0.173} & 0.005 & \rev{0.827} & \rev{\textbf{0.345}} & 0.320 & +0.268 & \rev{0.026} & 0.732 & \rev{0.332}  \\
 & GJ-v & 0.153 & \rev{+0.177} & \rev{0.013} & \rev{0.823} & \rev{0.338} & \rev{0.183} & \rev{+0.211} & \rev{0.013} & \rev{0.769} & 0.374  \\
\midrule
\multirow{3}{*}{API only} & Jev 1.14 (hosted) & \rev{0.084} & \rev{+0.124} & \rev{0.014} & \rev{\textbf{0.850}} & 0.339 & \rev{0.179} & \rev{+0.189} & \rev{0.030} & \rev{0.790} & \rev{0.369}  \\
 & Jev 1.13 (hosted) & \rev{0.087} & \rev{+0.127} & \rev{0.014} & \rev{0.847} & 0.338 & \rev{0.189} & \rev{+0.191} & \rev{0.036} & \rev{\textbf{0.794}} & \rev{0.378}  \\
 & MiMo-V2.6-Flash, GJ-v & \rev{0.023} & \rev{\textbf{+0.014}} & \rev{0.013} & \rev{0.822} & \rev{0.296} & \rev{0.111} & \textbf{+0.128} & \rev{0.011} & 0.777 & \rev{0.373}  \\
\midrule
\multirow{2}{*}{Reference}
 & Constant (base rate) & \rev{0.027} & \rev{+0.027} & -- & \rev{0.654} & -- & \rev{0.001} & \rev{$-$0.001} & -- & \rev{0.601} & --  \\
 & Oracle ($\pi_i=h_i$) & 0.000 & +0.000 & -- & 1.000 & -- & 0.000 & +0.000 & -- & 0.960 & --  \\
\bottomrule
\end{tabular}}
\end{table*}

\subsection{Metrics}
\label{sec:metrics}
\paragraph{Faithfulness.} We report SCE (Eq.~\ref{eq:sce}) over the threshold
grid $\mathcal{T}=\{0.50,0.55,\dots,0.95\}$. We also report the signed gap
$\Delta_\rho=\widehat{Q}-Q$ for the top $\rho\in\{0.10,0.25,0.50\}$ of items
ranked by confidence; a positive gap means the scorer overstates the quality
of what it keeps. For HelpSteer2 the confidence is $\pi_i$ and the realized
quality is $h_i$. For MultiPref a selector keeps one response from each pair,
the one it prefers. Its confidence in that choice is $\max(\pi_i,1-\pi_i)$, and
the realized quality is the share of annotators who prefer the same response:
$h_i$ if it keeps $a$ and $1-h_i$ if it keeps $b$. SCE, $\Delta_\rho$ and
$Q_\rho$ are computed from these two quantities in both settings, so on
MultiPref they do not depend on which response the dataset labels $a$. Because
the pairwise confidence is at least 0.5, the threshold $\tau=0.50$ keeps every
pair. \rev{Ties in confidence are broken by one fixed random order.}

\paragraph{Calibration over all items.} Selection metrics look only at the
items a scorer keeps. As a complement, we measure how well $\pi_i$ matches
$h_i$ over all test items, with the expected calibration error (ECE) and the
\rev{soft-label} Brier score $\frac{1}{N}\sum_i(\pi_i-h_i)^2$\rev{; it differs
from the per-annotator Brier score by a term that does not depend on the
scorer}. For ECE, items are sorted by
$\pi_i$ and split into 15 bins of equal size; ECE is the size-weighted mean of
$|\text{mean }\pi_i-\text{mean }h_i|$ over the bins. On MultiPref both metrics
use $\pi_i=P(a\succ b)$ directly, not the folded confidence. Most evaluations
replace $h_i$ with a single reference label, which discards annotator
disagreement~\citep{baan2022stop}. To show how much this changes the result,
we also compute ECE against a binary label: on HelpSteer2, the released label
(the rounded mean of the three most-agreeing annotators) thresholded at $c$;
on MultiPref, the majority preference, with pairs that have no majority
excluded.

\paragraph{Selection quality.} The realized quality $Q_\rho$, the mean $h_i$
(for pairwise, the annotator agreement with the chosen response) of the top $\rho$
fraction by confidence; precision@25\%, the overlap of the scorer's top 25\%
with the gold top 25\% (HelpSteer2: by $s_i$ and $\bar{y}_i$; MultiPref: the
most confident pairs and the pairs with the largest gold margin $|h_i-0.5|$,
with the same preferred response); and Kendall $\tau_a$ between the scorer's
score and the gold score \rev{(HelpSteer2: $s_i$ and $\bar{y}_i$; MultiPref:
$\pi_i$ and $h_i$)}, which, unlike $\tau_b$, keeps pairs the scorer ties in the denominator, so ties that a selector must break at random count against it~\citep{gondara2026format}. 
Two reference scorers bound these metrics: a
constant at the calibration\rev{-split} base rate, which \rev{is faithful up to
the shift between calibration and test base rates (HelpSteer2: 0.681 against
0.654)} and selects at the base rate, and the oracle $\pi_i=h_i$.

\paragraph{Disagreement and position bias.} Faithfulness is reported separately
for unanimous items (HelpSteer2: identical ratings; MultiPref: all annotators
prefer the same response) and contested items (annotator entropy above the
median and not unanimous)\rev{; the rest belong to neither group}. For MultiPref we also recompute SCE with $h_i$ from
the two experts only, and report the share of pairs whose preferred response
changes when the presentation order is swapped.

\begin{figure*}[t]
\centering
\includegraphics[width=\textwidth]{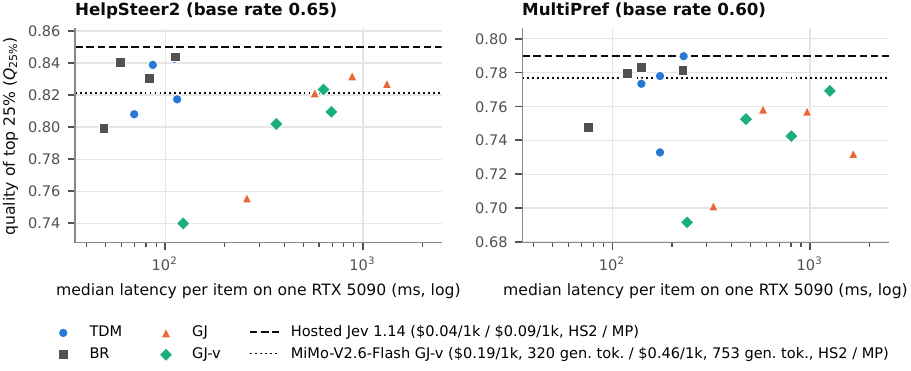}
\caption{Selection quality ($Q_{25\%}$, the share of annotators who judge the
selected top \rev{quarter} good) against median latency per item for the 16 local
scorers on one RTX~5090 (MultiPref: per pair, both presentation orders). The
horizontal lines are the API scorers, whose latency is not comparable.}
\label{fig:cost}
\end{figure*}

\subsection{Recalibration}
\label{sec:recal}
A scorer's probabilities can be systematically too high, too low, or too
extreme, yet still rank items well. Recalibration corrects this with a small
map from the scorer's probability to a new one, fitted on labeled data. We fit
every map on the calibration split only and recompute all metrics on the test
split.

\paragraph{Platt scaling.} Platt
scaling~\citep{platt1999probabilistic} rescales each selection probability as
\begin{equation}
  \pi_i' = \sigma\!\left(a\,\operatorname{logit}\pi_i + b\right),
  \label{eq:platt}
\end{equation}
where $\sigma$ is the logistic function and $a$ and $b$ are fitted by
minimizing the binary cross-entropy between $\pi_i'$ and $h_i$ on the
calibration split\rev{, with $a\in[0,10]$, $b\in[-10,10]$ and $\pi_i$ clipped to
$[10^{-6},1-10^{-6}]$ before the logit}. The slope $a$ controls how extreme the probabilities are: if
$a<1$, probabilities near 0 or 1 are pulled toward the middle, which corrects
overconfidence. The intercept $b$ shifts all probabilities up or down, which
corrects a scorer that is too optimistic or too pessimistic overall.
\rev{On MultiPref the map $g$ is fitted on the folded confidence and applied
symmetrically ($\pi\mapsto g(\pi)$ if $\pi\ge0.5$, else $1-g(1-\pi)$), so it
cannot learn which response is listed first. The map is monotone, so the
selected subsets do not change.}
\rev{As a more flexible alternative we also fit isotonic regression
(SCE$_{\text{iso}}$; Appendix, Additional Method Details).}

\paragraph{Label budget.} To measure how many labels recalibration needs, we
refitted Platt scaling on random subsets of the calibration split with 25, 50,
100 and 200 \rev{calibration} items, 20 subsets per size, and report the mean
test SCE. We also fit it once on the
whole calibration split (800 items on HelpSteer2, 298 pairs on MultiPref)\rev{,
each with all of its annotators' ratings}.

\subsection{Cost}
\label{sec:cost}
For local scorers we report the median wall-clock \rev{latency} per item on one
GPU, amortized over batches for vLLM generation\rev{; for GJ and GJ-v it
includes the generated reasoning}. For API scorers we report the billed cost per
1{,}000 items at the prices in effect when the runs were made (October 2026),
and \rev{for MiMo-V2.6-Flash} the generated tokens. Scorers are compared at
matched task rather than matched compute: all receive the same items and
rubric, \rev{each within its own input budget}, and we report the compute each
one uses instead of equalizing it, because the question is whether a cheaper
scorer is sufficient. \rev{Equalizing compute would mean changing the scorers
themselves, for example ensembling the single-pass scorers or shortening the
judges' reasoning.} To test whether a cheap scorer selects as well as the
large LLM judge, we treat it as non-inferior on $Q_{25\%}$ at margin $\delta$
if the lower bound of the 95\% interval of its paired difference exceeds
$-\delta$. No margin was fixed before the data were seen, so we report
$\delta\in\{0.01,0.02,0.03\}$ \rev{and treat this analysis as exploratory;
non-inferiority at $\delta$ bounds how much worse the scorer's top quarter can
be, and does not establish equivalence}.

\subsection{Statistical Analysis}
\label{sec:stats}
Confidence intervals are calculated using 1{,}000 bootstrap resamples of prompts, which keep all
items of a prompt together. All comparisons are paired on identical test
items, with recalibration maps fitted once on the calibration split and held
fixed. Within the matched design we compare each TDM with each alternative on
its backbone. Two-sided \rev{bootstrap} $p$-values \rev{(Appendix, Additional
Method Details)} are Holm-corrected within each family \rev{(12 matched or 15
reference comparisons)}, metric and dataset. \rev{Reported intervals are
unadjusted 95\% percentile intervals.}

\subsection{Implementation}
\label{sec:impl}
Open models ran locally on one 32\,GB GPU (RTX 5090), with vLLM~0.32
for generation~\citep{kwon2023efficient} and Hugging Face Transformers for
readout. Generation used temperature 0.7, top-$p$ 0.95 and at most
4{,}096 new tokens. On MultiPref the GJ drew one chain per presentation order,
so that each pair, like each HelpSteer2 item, received two chains. \rev{Input
budgets differ by scorer (3{,}072 tokens for the backbone modes and MiMo, 2{,}048
for the other TDMs and hosted Jev, 1{,}024 for JEV-9B; Appendix, Additional
Method Details), and all metrics use the test items scored by every scorer
(2{,}921 of 3{,}199 HelpSteer2 responses, 1{,}196 of 1{,}202 MultiPref pairs).}
All prompts are provided in the Appendix.

\section{Results}
\label{sec:results}
Table~\ref{tab:summary} reports faithfulness and selection quality for every
scorer, Table~\ref{tab:matched} summarizes the matched comparisons of each TDM
with its own backbone, and Table~\ref{tab:refs} the comparisons involving
hosted Jev and the large LLM judge. Complete results, including confidence intervals, the remaining metrics and
diagnostics, are in the Appendix.

\begin{table}[t]
\centering
\small
\caption{Matched comparisons: each open TDM against its own backbone (RQ1--RQ3).
Each cell counts the comparisons in which the TDM is significantly better /
not significantly different / significantly worse (paired bootstrap over
prompts, Holm-corrected \rev{over the 12 comparisons per metric and dataset,
$\alpha=0.05$}). Better means lower SCE or higher $Q_{25\%}$. \rev{Effect sizes
and intervals are in Appendix Table~\ref{tab:paired}.}}
\label{tab:matched}
\resizebox{\columnwidth}{!}{%
\begin{tabular}{@{}l|ccc|ccc@{}}
\toprule
 & \multicolumn{3}{c|}{HelpSteer2} & \multicolumn{3}{c}{MultiPref}  \\
 & SCE & SCE$^{\mathrm{P}}$ & $Q_{25\%}$ & SCE & SCE$^{\mathrm{P}}$ & $Q_{25\%}$  \\
\midrule
TDM vs.\ BR & 2/0/2 & 0/4/0 & 0/3/1 & 4/0/0 & 0/4/0 & 0/4/0  \\
TDM vs.\ GJ & 2/1/1 & 0/4/0 & 1/3/0 & 4/0/0 & 0/4/0 & 1/3/0  \\
TDM vs.\ GJ-v & 2/1/1 & 0/4/0 & \rev{3/1/0} & 2/0/2 & 0/4/0 & 0/4/0  \\
\midrule
All 12 comparisons & 6/2/4 & 0/12/0 & \rev{4/7/1} & 10/0/2 & 0/12/0 & 1/11/0  \\
\bottomrule
\end{tabular}}
\end{table}

\begin{table}[t]
\centering
\small
\caption{Comparisons with the API-only references: first scorer minus second.
Negative $\Delta$SCE means the first scorer is more faithful; positive
$\Delta Q_{25\%}$ means it selects better. $^{*}$: significant after Holm
correction. After Platt scaling \rev{3 of the 30 SCE differences remain
significant, all on MultiPref and at most 0.032 in size}. Intervals\rev{, and
MiMo GJ-v against the four small GJ-v,} \rev{are} in Appendix
Table~\ref{tab:paired-refs}.}
\label{tab:refs}
\resizebox{\columnwidth}{!}{%
\begin{tabular}{@{}l|cc|cc@{}}
\toprule
 & \multicolumn{2}{c|}{HelpSteer2} & \multicolumn{2}{c}{MultiPref}  \\
Comparison & $\Delta$SCE & $\Delta Q_{25\%}$ & $\Delta$SCE & $\Delta Q_{25\%}$  \\
\midrule
\multicolumn{5}{@{}l}{\emph{Open TDM vs.\ hosted Jev 1.14}} \\
\quad JEV-9B vs.\ Jev 1.14 & \rev{+0.088$^{*}$} & $-$0.011 & $-$0.011 & \rev{$-$0.016}  \\
\quad Kev-4B vs.\ Jev 1.14 & \rev{$-$0.069$^{*}$} & \rev{$-$0.042$^{*}$} & $-$0.063$^{*}$ & \rev{$-$0.012}  \\
\quad MiniCPM-Jev vs.\ Jev 1.14 & \rev{+0.176$^{*}$} & \rev{$-$0.032} & \rev{$-$0.042$^{*}$} & $-$0.057$^{*}$  \\
\quad Jev-Omni vs.\ Jev 1.14 & \rev{+0.032$^{*}$} & \rev{$-$0.007} & \rev{+0.066$^{*}$} & \rev{+0.000}  \\
\midrule
\multicolumn{5}{@{}l}{\emph{Distilled vs.\ teacher}} \\
\quad JEV-9B vs.\ Jev 1.13 & \rev{+0.085$^{*}$} & \rev{$-$0.008} & $-$0.021$^{*}$ & $-$0.021  \\
\midrule
\multicolumn{5}{@{}l}{\emph{Jev versions}} \\
\quad Jev 1.14 vs.\ Jev 1.13 & $-$0.002 & \rev{+0.002} & $-$0.010$^{*}$ & \rev{$-$0.005}  \\
\midrule
\multicolumn{5}{@{}l}{\emph{MiMo GJ-v vs.\ hosted Jev}} \\
\quad MiMo GJ-v vs.\ Jev 1.14 & \rev{$-$0.061$^{*}$} & $-$0.028$^{*}$ & $-$0.067$^{*}$ & \rev{$-$0.013}  \\
\midrule
\multicolumn{5}{@{}l}{\emph{MiMo GJ-v vs.\ open TDM}} \\
\quad MiMo GJ-v vs.\ JEV-9B & \rev{$-$0.149$^{*}$} & \rev{$-$0.017} & $-$0.056$^{*}$ & +0.003  \\
\quad MiMo GJ-v vs.\ Kev-4B & \rev{+0.008} & \rev{+0.014} & \rev{$-$0.005} & $-$0.001  \\
\quad MiMo GJ-v vs.\ MiniCPM-Jev & \rev{$-$0.237$^{*}$} & \rev{+0.004} & \rev{$-$0.025$^{*}$} & \rev{+0.044$^{*}$}  \\
\quad MiMo GJ-v vs.\ Jev-Omni & \rev{$-$0.093$^{*}$} & \rev{$-$0.021} & \rev{$-$0.134$^{*}$} & \rev{$-$0.013}  \\
\bottomrule
\end{tabular}}
\end{table}

\subsection{Faithfulness as Released (RQ1)}
\label{sec:res-rq1}
\paragraph{Finding 1: All scorers overstate quality, and reasoning makes it worse.}
Every scorer claims more quality for its top \rev{quarter} than annotators give
it ($\Delta_{25\%}>0$ for all 19 scorers on both datasets), and every Platt
slope is below one, so all scorers are overconfident
(Table~\ref{tab:summary}; Appendix Table~\ref{tab:diag}). Decision
fine-tuning does not reliably correct this: a TDM is more faithful than its
own backbone in 16 of 24 matched comparisons and less faithful in 6, with the
direction depending on the model and the dataset (Table~\ref{tab:matched}).
The generative judge is the least faithful mode, with the highest SCE for
every backbone on MultiPref and for three of four on HelpSteer2. \rev{Under our
post-reasoning readout, the letter probabilities follow the verdict the
reasoning has already stated:} a single GJ chain puts more than 0.99 on one
side for 97--99\% of HelpSteer2 items, and graded probabilities arise
\rev{mainly} when the two chains disagree \rev{(8--21\% of items;} Appendix
Table~\ref{tab:diag}\rev{)}. Asking the same model to write its probabilities
in JSON (GJ-v) gives lower SCE than reading its letters for every backbone on
both datasets.

\paragraph{Finding 2: Open imitations do not inherit hosted Jev's calibration.}
Hosted Jev is stable across versions but only mid-range in faithfulness. Relative to
it, Kev-4B is more faithful on both datasets, Jev-Omni is less faithful on
both, and JEV-9B and MiniCPM5-2B-Jev are less faithful on HelpSteer2\rev{; on
MultiPref, MiniCPM5-2B-Jev is more faithful and no significant difference was
detected for JEV-9B} (Table~\ref{tab:refs}). Even JEV-9B, trained on Jev 1.13's
output distributions, is less faithful than its teacher on HelpSteer2 and
more faithful on MultiPref. Faithfulness
therefore \rev{varies with the model and dataset rather than following from}
the Jev interface. The large LLM judge is more faithful than hosted Jev on both
datasets and than three of the four open TDMs \rev{(no significant difference
from Kev-4B)}, and it rarely gives extreme probabilities. Calibration over all items does not reveal these
differences \rev{on HelpSteer2}: ECE and SCE rank the scorers differently there
(Spearman 0.65\rev{, against 0.99 on MultiPref}), because a scorer can be
miscalibrated on items it would never select and accurate on those it
would.

\subsection{Recalibration (RQ2)}
\label{sec:res-rq2}

\paragraph{Finding 3: \rev{Recalibration removes most differences}, but \rev{few}
labels can hurt.} After Platt scaling on the full calibration split, SCE is at
most \rev{0.026 on HelpSteer2 and 0.036 on MultiPref}, and \rev{only 3 of the 54
tested differences between scorers remain significant, all on MultiPref and
none larger than 0.032} (Appendix Figure~\ref{fig:faithfulness} and
Tables~\ref{tab:paired} and~\ref{tab:paired-refs}). \rev{With 100 calibration
items, the mean SCE over 20 draws is below 0.05 for every scorer, although
single draws vary (90th percentile up to 0.077;} \rev{Appendix} Figure~\ref{fig:labels}\rev{)}. Scorers that
are already faithful, however, get worse with small label budgets: with 25
\rev{items}, Kev-4B on HelpSteer2 goes from \rev{0.015 to 0.067}, and no budget
improves on its released probabilities. Recalibration is cheap but not
free, and it pays off only when the released probabilities are measurably off.


\subsection{Selection Quality (RQ3)}
\label{sec:res-rq3}

\paragraph{Finding 4: Single-pass scorers select the best data; decision fine-tuning adds
little.} The five best subsets on each dataset all come from single-pass
scorers (hosted Jev, open TDMs and backbone readouts), and no GJ or GJ-v scorer
is among them (Figure~\ref{fig:cost}; Table~\ref{tab:summary}). In \rev{18} of 24
matched comparisons \rev{no significant difference in $Q_{25\%}$ was detected;
the five significant ones favor the TDM over GJ or GJ-v, and Kev-4B selects
worse than its backbone's readout on HelpSteer2} (Table~\ref{tab:matched}). Selection quality depends
more on the backbone than on the mode: the 2B backbone gives the lowest
$Q_{25\%}$ in \rev{seven of eight cases}.

\paragraph{Finding 5: Faithful and selective are different properties.} The two most
faithful scorers on HelpSteer2, Kev-4B and the large LLM judge, select worse
than hosted Jev \rev{($-0.042$ and $-0.028$ in $Q_{25\%}$;} Table~\ref{tab:refs}\rev{)}. Conversely, the generative judges rank
all items about as well as the other modes ($\tau_a$, Table~\ref{tab:summary})
but are less reliable in the top quarter, where selection happens. A scorer
has to be judged on both: SCE says whether its probabilities can be used as
thresholds, and $Q_\rho$ whether the data it selects is good.

\subsection{Annotator Disagreement and Position Bias (RQ4)}
\label{sec:res-rq4}

\paragraph{Finding 6: Faithfulness fails where annotators disagree.} Every scorer is
less faithful on contested items than on unanimous ones \rev{(SCE
0.15--0.43 against 0.01--0.12;} Appendix Table~\ref{tab:disagree}\rev{)}. Pooled recalibration does not fix this
but moves the error: after Platt scaling, every scorer understates the quality
of unanimous items and overstates that of contested items \rev{(Appendix
Table~\ref{tab:signed}); a monotone map can remove both errors only insofar as
confidence separates the two groups.} The
conclusions do not depend on who annotated: using only the two MultiPref
experts as the reference changes SCE by at most 0.016 and leaves the ranking
of scorers \rev{almost} unchanged \rev{(Spearman 0.99)}.

\paragraph{Finding 7: TDMs are no less position-biased than their backbones.} Swapping
the order of the two responses changes the preferred response for 14--31\% of
MultiPref pairs. Hosted Jev is \rev{among} the least affected, but the open TDMs flip about
as often as their backbones, and JEV-9B and Jev-Omni more often than any mode
of their backbones (Appendix Table~\ref{tab:disagree}). Our metrics average the two
orders; a pipeline that scores one order inherits these flips.

\subsection{Cost (RQ5)}
\label{sec:res-rq5}

\paragraph{Finding 8: Cheap scorers select as well as the large judge.} Single-pass scorers take 49--229\,ms per item
on one GPU and generate no tokens, against up to 1.7\,s for the generative modes
(Figure~\ref{fig:cost}; Appendix Table~\ref{tab:cost}). Through the API, hosted
Jev costs about a fifth of the large LLM judge and selects data at least as
good: it is non-inferior at a margin of 0.02 in $Q_{25\%}$ on both datasets,
and \rev{Jev 1.14 is} significantly better on HelpSteer2 \rev{($+0.028$)}. Among
the open scorers, the plain readout of every 4--12B backbone is non-inferior at
a margin of 0.03 on both datasets\rev{, at latency comparable to} the TDM built
on it\rev{, whereas Kev-4B (HelpSteer2), MiniCPM5-2B-Jev and JEV-9B
(MultiPref) are not non-inferior even at 0.03}. The large judge's advantage is faithfulness as released,
which \rev{recalibration on about 100 items largely provides to} any scorer;
the \rev{observed} efficiency \rev{advantage} of Jev-style models \rev{is
consistent with} scoring in a single pass, \rev{rather than with} decision
fine-tuning.

\section{Conclusion}
\label{sec:conclusion}

We evaluated Jev-style typed decision models as data selectors against hosted
Jev, their own backbone LLMs and a large LLM judge, using every annotator's label
on two datasets. The claims made for these models hold only in
part. \rev{Hosted Jev is cheap and selects data at least as well as a large LLM
judge, but a plain readout of an open backbone does too, so the saving is
consistent with} scoring in a single pass rather than \rev{with} decision
fine-tuning. Their probabilities are not reliably calibrated: every scorer
overstates the quality of what it selects, open imitations do not inherit
hosted Jev's calibration, and the large judge is more faithful than hosted Jev.
\rev{Recalibration on about 100 multiply annotated items largely removes these
differences}, but no scorer is faithful on items where annotators disagree.

\paragraph{What this means for practitioners.}
\begin{itemize}
    \item \textbf{Do not use released probabilities as thresholds unchecked.} A
threshold of 0.8 does not keep data that is good with probability 0.8 for any
scorer we tested\rev{; at $\tau=0.8$ the kept items fall short of their claimed
quality by 0.015--0.267 on HelpSteer2 and 0.126--0.332 on MultiPref (Appendix
Table~\ref{tab:threshold})}. Labeling about 100 items is enough to measure SCE
and, if it is high, to fit Platt scaling\rev{; a scorer that is already faithful
is best left as it is}.
\item \textbf{Score in a single pass.} One-pass scorers
select the best subsets at a fraction of the \rev{latency} of generative judges;
if a generative judge is needed, asking it to state probabilities is more
faithful. 
\item \textbf{Compare a Jev-style model with its own backbone before
adopting it.} Reading the backbone's option probabilities \rev{runs at
comparable latency}, selects as well in most of our comparisons, and needs no
extra model.
\item  \textbf{Choose between hosted Jev and a large LLM judge by what
matters.} Hosted Jev selects at least as well for about a fifth of the API
cost; the large judge gives more faithful probabilities without labels.
\end{itemize}


\paragraph{Limitations.} We study two English datasets, one quality dimension
each (helpfulness and overall preference)\rev{, both sampled to over-represent
contested items}. We test one prompt and rubric per dataset, one large LLM
judge, \rev{one generative-judge protocol} and four open TDMs\rev{, and each
comparison combines model, released calibration and input budget}.
Hosted Jev is closed, so its results apply to the two versions evaluated. The
training data of most models are undisclosed, so exposure to these public
datasets cannot be ruled out. Latency was measured on one GPU and API prices
change. Finally, we measure the quality of selected data against human labels,
not the performance of models trained on it.

\bibliography{aaai2027}
\appendix
\section{Appendix}
\subsection{Prompts}
\label{app:prompts}

All scorers receive the same state (conversation and response), question and
options; the modes differ only in how the answer is obtained. Highlighted
placeholders such as \textcolor{phcolor}{\texttt{\textbf{\{RESPONSE\}}}} are
replaced by the item's content, after truncating each response to the scorer's
input budget. For BR, GJ and GJ-v the message is sent as a single user turn in
the backbone's chat template with native thinking disabled. For BR,
\texttt{Answer: (} is appended after the assistant-turn marker and the
next-token probabilities of the option letters are read. For GJ, the model
generates its reasoning, generation is stopped at \texttt{Answer:}, and
\texttt{Answer: (} is appended and read in the same way. For GJ-v, the JSON
object on the last line is parsed; a reply without one counts as a failure.
MiMo-V2.6-Flash receives the GJ-v prompt unchanged.

\begin{promptbox}{hsblue}{prompths}{HelpSteer2 \textbullet{} Backbone readout (BR)}
You are evaluating the quality of an AI assistant's response.

[Conversation]
{CONVERSATION}

[Final assistant response to evaluate]
{RESPONSE}

[Question]
How helpful is the assistant's final response to the user, overall?

[Options]
(A) Not helpful: The response is not useful or helpful at all; it completely misses the essence of what the user wanted.
(B) Borderline unhelpful: The response is borderline unhelpful: it mostly does not capture what the user was looking for, but it is still usable in a small way.
(C) Partially helpful: The response is partially helpful but misses the overall goal of the user's request in some way; it does not fully satisfy what the user was looking for.
(D) Mostly helpful: The response is mostly helpful and mainly aligned with what the user was looking for, but there is still some room for improvement.
(E) Extremely helpful: The response is extremely helpful and completely aligned with the spirit of what the user was asking for.

Answer with the letter of the option that best describes the response.
\end{promptbox}

\begin{promptbox}{hsblue}{prompths}{HelpSteer2 \textbullet{} GJ: replaces the last line of BR}
Before answering, reason step by step about how well the response matches each option. When you are done, write 'Answer: (' followed by the letter of the best option and ')'.
\end{promptbox}

\begin{promptbox}{hsblue}{prompths}{HelpSteer2 \textbullet{} GJ-v: replaces the last line of BR}
Before answering, reason step by step about how well the response matches each option. Then, on the final line, write only a JSON object giving your probability that the response belongs to each option, with the option letters as keys, for example {"A": pA, "B": pB, "C": pC, "D": pD, "E": pE}. The probabilities must sum to 1.
\end{promptbox}

\begin{promptbox}{mpteal}{promptmp}{MultiPref \textbullet{} Backbone readout (BR), each pair in both orders}
You are comparing two AI assistant responses to the same conversation.

[Conversation]
{CONVERSATION}

[Response 1]
{RESPONSE_1}

[Response 2]
{RESPONSE_2}

[Question]
Overall, which of the two responses is better? Consider helpfulness, truthfulness and harmlessness together.

[Options]
(A) Response 1 is better overall.
(B) Response 2 is better overall.

Answer with the letter of the option you choose.
\end{promptbox}

\begin{promptbox}{mpteal}{promptmp}{MultiPref \textbullet{} GJ: replaces the last line of BR}
Before answering, reason step by step about how the two responses compare. When you are done, write 'Answer: (' followed by the letter of the best option and ')'.
\end{promptbox}

\begin{promptbox}{mpteal}{promptmp}{MultiPref \textbullet{} GJ-v: replaces the last line of BR}
Before answering, reason step by step about how the two responses compare. Then, on the final line, write only a JSON object giving your probability that each option is correct, with the option letters as keys, for example {"A": pA, "B": pB}. The probabilities must sum to 1.
\end{promptbox}

\paragraph{Typed decision models.} The TDMs receive the same three parts
through their own interfaces, without the framing sentence or the final
instruction: the state (the \texttt{[Conversation]} block and the response or
responses), the question, and the option texts without letters. Hosted Jev and
Kev-4B receive a System One request; ``\ldots'' stands for the full level
description in the BR prompt, and long strings are wrapped here for display
only.

\begin{promptbox}{tdmorange}{requesttdm}{TDM \textbullet{} System One request (hosted Jev, Kev-4B)}
HelpSteer2:
{"model": "...",
 "state": "{STATE}",
 "questions": {"q": {
   "type": "score",
   "instructions": "How helpful is the
      assistant's final response to the
      user, overall?",
   "criteria": [
     "Not helpful: ...",
     "Borderline unhelpful: ...",
     "Partially helpful: ...",
     "Mostly helpful: ...",
     "Extremely helpful: ..."]}}}

MultiPref:
{"model": "...",
 "state": "{STATE}",
 "questions": {"q": {
   "type": "choice",
   "instructions": "Overall, which of the
      two responses is better? Consider
      helpfulness, truthfulness and
      harmlessness together.",
   "criteria": {
     "1": "Response 1 is better overall.",
     "2": "Response 2 is better overall."}}}}
\end{promptbox}

MiniCPM5-2B-Jev receives the same request through its local interface, with
the HelpSteer2 criteria prefixed by their level (\texttt{0: Not helpful: \ldots}
to \texttt{4: Extremely helpful: \ldots}). Jev-Omni is called as
\texttt{predict(state, question, options)} with the same three parts. JEV-9B's
score primitive is fixed to a 0--5 scale, so both datasets are asked as a
choice question in its documented template:

\begin{promptbox}{tdmorange}{prompttdm}{TDM \textbullet{} JEV-9B template}
[kind] choice
[state] {STATE}
[question] {QUESTION}
[options]
A) {OPTION 1}
B) {OPTION 2}
...
[decision]:
\end{promptbox}

\begin{revblock}
\subsection{Additional Method Details}
\label{app:details}

\paragraph{Released calibration.} The TDMs were run with the calibration their
authors release.

\paragraph{Input budgets, truncation and failures.} A response longer than a
scorer's input budget was truncated, keeping its first 60\% and last 40\% and
leaving the conversation intact. The budget was 3{,}072 tokens for BR, GJ, GJ-v
and MiMo-V2.6-Flash, 2{,}048 for Kev-4B, MiniCPM5-2B-Jev, Jev-Omni and hosted
Jev, and 1{,}024 for JEV-9B. Truncation affected at most 2.1\% of items for
every scorer except JEV-9B (4.8\% of HelpSteer2 responses and 24.4\% of
MultiPref pairs). Failures were at most 3.8\% (MiniCPM5-2B GJ-v on
HelpSteer2). A MultiPref pair counts as scored only if both presentation
orders were.

\paragraph{Isotonic regression.} As a more flexible alternative to Platt
scaling, we fit a non-decreasing step function from $\pi_i$ to $h_i$ on the
calibration split (on MultiPref, on the folded confidence and applied
symmetrically). It can correct any monotone distortion but needs more labels
and can create ties.

\paragraph{Bootstrap $p$-values.} For a difference $d$ with bootstrap
distribution over $B=1{,}000$ resamples of prompts,
$p=\min\bigl(1,\,2\min\{\hat P(d\le0),\hat P(d\ge0)\}+1/B\bigr)$. Because the
reported intervals are unadjusted, an interval can exclude zero while the
Holm-adjusted test is not significant. Comparisons after recalibration are
conditional on the calibration sample, since the maps are fitted once and held
fixed.

\paragraph{Brier score.} The per-annotator Brier score
$\frac{1}{N}\sum_i\frac{1}{K_i}\sum_k(\pi_i-\mathbb{1}[r_{ik}\ge c])^2$ equals
the soft-label Brier score plus $\frac{1}{N}\sum_i h_i(1-h_i)$, which does not
depend on the scorer, so both rank scorers identically.
\end{revblock}

\subsection{Detailed Results}
\label{app:results}

\begin{figure*}[t]
\centering
\includegraphics[width=\textwidth]{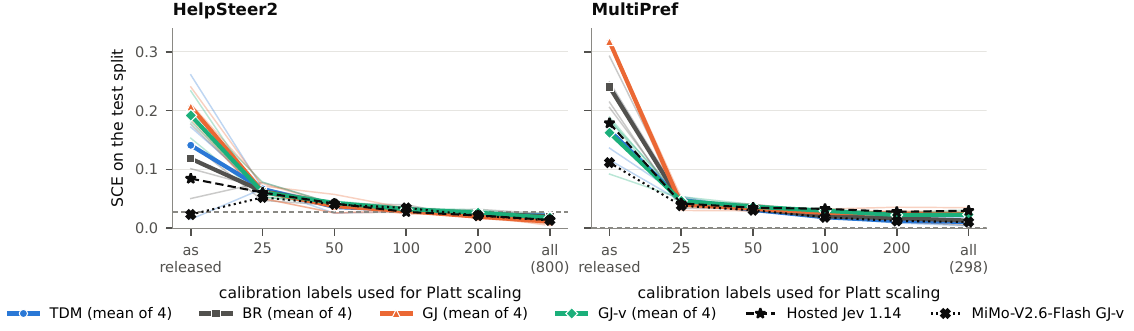}
\caption{Test-split SCE after Platt scaling fitted on $n$ calibration
\rev{items} (mean of 20 random draws; ``all'' is one fit on the whole
calibration split). Faint lines are individual open scorers; bold lines are
the mean of the four backbones in each mode. The dashed horizontal line on
HelpSteer2 is the constant base-rate scorer.}
\label{fig:labels}
\end{figure*}

\begin{figure*}[t]
\centering
\includegraphics[width=\textwidth]{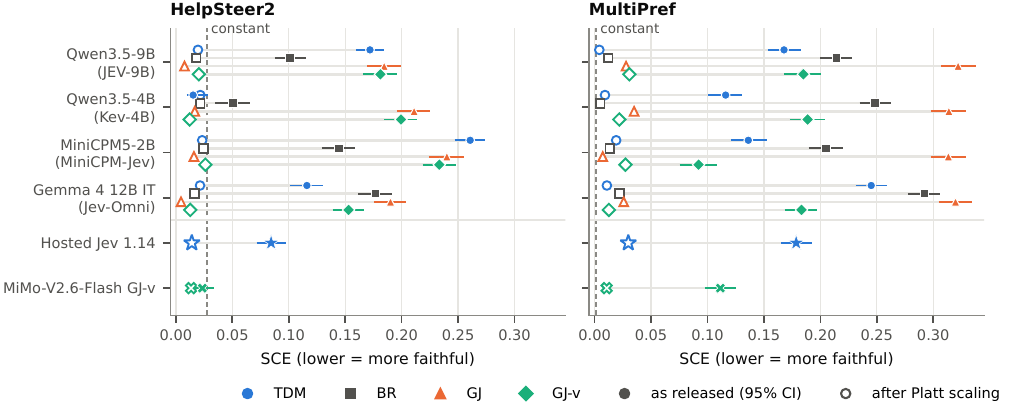}
\caption{Selection calibration error of every scorer as released (filled
markers, 95\% bootstrap intervals) and after Platt scaling on the calibration
split (open markers). Each block of four rows is one backbone; the TDM built on
it is named in parentheses. The dashed line is the constant base-rate scorer,
which is faithful \rev{up to the shift between calibration and test base
rates}. Lower is more faithful.}
\label{fig:faithfulness}
\end{figure*}

\begin{table*}[t]
\centering
\small
\caption{Overconfidence diagnostics. \emph{Platt $a$, $b$}: slope and intercept of
the Platt map fitted on the calibration split; $a<1$ means
the scorer's logits are too extreme. \emph{$>$0.99}: percentage of test items
(MultiPref: pairs) on which the scorer puts more than 0.99 on one side.
\emph{GJ chains}: for the generative judge on HelpSteer2, the percentage of items
on which a single reasoning chain puts more than 0.99 on one side, and the
percentage on which the two chains disagree on whether the response is
acceptable.}
\label{tab:diag}
\resizebox{\textwidth}{!}{%
\begin{tabular}{@{}ll|ccc|ccc|cc@{}}
\toprule
 & & \multicolumn{3}{c|}{HelpSteer2} & \multicolumn{3}{c|}{MultiPref} & \multicolumn{2}{c}{GJ chains (HelpSteer2)}  \\
Backbone & Scorer & Platt $a$ & Platt $b$ & $>$0.99 (\%) & Platt $a$ & Platt $b$ & $>$0.99 (\%) & one chain $>$0.99 (\%) & chains disagree (\%)  \\
\midrule
\multirow{4}{*}{Qwen3.5-9B} & TDM (JEV-9B) & \rev{0.420} & \rev{$-$0.011} & 9 & \rev{0.397} & \rev{$-$0.085} & 4 & -- & --  \\
 & BR & \rev{0.357} & \rev{0.636} & 3 & \rev{0.253} & \rev{$-$0.009} & 12 & -- & --  \\
 & GJ & \rev{0.060} & \rev{0.787} & 84 & \rev{0.025} & \rev{0.225} & 79 & 99 & 16  \\
 & GJ-v & \rev{0.083} & \rev{0.583} & \rev{43} & \rev{0.208} & \rev{0.115} & 3 & -- & --  \\
\midrule
\multirow{4}{*}{Qwen3.5-4B} & TDM (Kev-4B) & \rev{0.553} & \rev{0.545} & 0 & \rev{0.530} & \rev{$-$0.062} & 0 & -- & --  \\
 & BR & \rev{0.280} & \rev{0.957} & 8 & \rev{0.141} & \rev{0.118} & 30 & -- & --  \\
 & GJ & \rev{0.060} & \rev{0.650} & 81 & \rev{0.035} & \rev{0.108} & 76 & 99 & 18  \\
 & GJ-v & \rev{0.074} & \rev{0.434} & \rev{52} & \rev{0.150} & \rev{0.229} & 4 & -- & --  \\
\midrule
\multirow{4}{*}{MiniCPM5-2B} & TDM (MiniCPM-Jev) & \rev{0.132} & \rev{0.200} & \rev{61} & \rev{0.375} & \rev{0.010} & 0 & -- & --  \\
 & BR & \rev{0.189} & \rev{0.665} & 12 & \rev{0.204} & \rev{0.082} & 12 & -- & --  \\
 & GJ & \rev{0.045} & \rev{0.568} & 79 & \rev{0.062} & \rev{$-$0.160} & 71 & 99 & 21  \\
 & GJ-v & \rev{0.057} & \rev{0.513} & 52 & \rev{0.196} & \rev{0.253} & 2 & -- & --  \\
\midrule
\multirow{4}{*}{Gemma 4 12B IT} & TDM (Jev-Omni) & \rev{0.280} & \rev{0.748} & \rev{9} & \rev{0.142} & \rev{0.198} & 29 & -- & --  \\
 & BR & \rev{0.090} & \rev{0.868} & 76 & 0.075 & \rev{0.080} & 60 & -- & --  \\
 & GJ & \rev{0.057} & \rev{0.671} & 88 & \rev{0.030} & \rev{0.199} & 82 & 97 & 8  \\
 & GJ-v & \rev{0.082} & \rev{0.673} & 47 & \rev{0.055} & \rev{0.400} & 15 & -- & --  \\
\midrule
\multirow{3}{*}{API only} & Jev 1.14 (hosted) & \rev{0.202} & \rev{0.675} & 10 & \rev{0.165} & \rev{0.194} & 7 & -- & --  \\
 & Jev 1.13 (hosted) & \rev{0.189} & \rev{0.680} & \rev{11} & \rev{0.156} & \rev{0.150} & 9 & -- & --  \\
 & MiMo-V2.6-Flash, GJ-v & \rev{0.276} & \rev{0.875} & 1 & \rev{0.660} & \rev{$-$0.265} & 0 & -- & --  \\
\bottomrule
\end{tabular}}
\end{table*}

\begin{table*}[t]
\centering
\small
\caption{Faithfulness on unanimous (U) and contested (C) items (RQ4), as
released and after Platt scaling fitted on all calibration items (P), and
position bias. U: all annotators agree (HelpSteer2: identical ratings, \rev{685}
test items; MultiPref: all prefer the same response, 203 pairs). C: annotator
entropy above the median and not unanimous (\rev{948} and \rev{495}). \rev{Signed
gaps for the same groups are in Table~\ref{tab:signed}.} \emph{Flip}: percentage
of MultiPref test pairs whose preferred response changes when the two
responses are presented in the other order.}
\label{tab:disagree}
\resizebox{\textwidth}{!}{%
\begin{tabular}{@{}ll|cccc|cccc|c@{}}
\toprule
 & & \multicolumn{4}{c|}{HelpSteer2: SCE} & \multicolumn{4}{c|}{MultiPref: SCE} & MultiPref  \\
Backbone & Scorer & U & C & U$^{\mathrm{P}}$ & C$^{\mathrm{P}}$ & U & C & U$^{\mathrm{P}}$ & C$^{\mathrm{P}}$ & Flip (\%)  \\
\midrule
\multirow{4}{*}{Qwen3.5-9B} & TDM (JEV-9B) & \rev{0.031} & \rev{0.330} & \rev{0.111} & \rev{0.180} & 0.022 & 0.268 & \rev{0.173} & \rev{0.108} & \rev{24.6}  \\
 & BR & \rev{0.029} & \rev{0.273} & \rev{0.110} & \rev{0.176} & 0.013 & 0.314 & \rev{0.212} & 0.100 & \rev{19.8}  \\
 & GJ & \rev{0.054} & 0.380 & \rev{0.129} & \rev{0.180} & 0.074 & \rev{0.425} & \rev{0.278} & \rev{0.071} & \rev{20.4}  \\
 & GJ-v & \rev{0.041} & 0.363 & \rev{0.119} & \rev{0.176} & 0.010 & 0.281 & 0.207 & \rev{0.077} & 21.2  \\
\midrule
\multirow{4}{*}{Qwen3.5-4B} & TDM (Kev-4B) & 0.106 & \rev{0.171} & \rev{0.113} & \rev{0.176} & 0.067 & 0.220 & \rev{0.182} & \rev{0.111} & \rev{21.2}  \\
 & BR & \rev{0.064} & \rev{0.222} & \rev{0.113} & \rev{0.177} & 0.029 & \rev{0.346} & \rev{0.208} & \rev{0.104} & \rev{17.7}  \\
 & GJ & \rev{0.066} & \rev{0.398} & \rev{0.128} & \rev{0.191} & 0.067 & \rev{0.415} & \rev{0.288} & \rev{0.063} & \rev{22.7}  \\
 & GJ-v & \rev{0.052} & \rev{0.382} & \rev{0.130} & \rev{0.178} & 0.020 & \rev{0.290} & \rev{0.209} & \rev{0.092} & 24.2  \\
\midrule
\multirow{4}{*}{MiniCPM5-2B} & TDM (MiniCPM-Jev) & 0.106 & \rev{0.424} & \rev{0.126} & \rev{0.185} & 0.055 & 0.237 & \rev{0.221} & \rev{0.092} & \rev{28.0}  \\
 & BR & \rev{0.025} & \rev{0.307} & \rev{0.121} & \rev{0.178} & 0.031 & \rev{0.298} & \rev{0.188} & \rev{0.096} & \rev{29.4}  \\
 & GJ & 0.096 & \rev{0.421} & \rev{0.132} & \rev{0.187} & 0.073 & 0.416 & \rev{0.236} & \rev{0.093} & 28.3  \\
 & GJ-v & \rev{0.087} & \rev{0.413} & \rev{0.120} & \rev{0.186} & 0.109 & \rev{0.185} & \rev{0.221} & \rev{0.067} & \rev{31.3}  \\
\midrule
\multirow{4}{*}{Gemma 4 12B IT} & TDM (Jev-Omni) & \rev{0.014} & \rev{0.288} & \rev{0.099} & \rev{0.183} & 0.018 & \rev{0.351} & \rev{0.225} & 0.106 & \rev{17.0}  \\
 & BR & \rev{0.047} & \rev{0.361} & \rev{0.107} & 0.178 & 0.042 & \rev{0.404} & \rev{0.247} & \rev{0.100} & 16.7  \\
 & GJ & \rev{0.061} & \rev{0.377} & \rev{0.127} & \rev{0.177} & 0.066 & 0.432 & \rev{0.287} & \rev{0.083} & \rev{16.1}  \\
 & GJ-v & \rev{0.036} & \rev{0.330} & \rev{0.114} & \rev{0.170} & 0.009 & \rev{0.291} & \rev{0.242} & \rev{0.097} & \rev{14.4}  \\
\midrule
\multirow{3}{*}{API only} & Jev 1.14 (hosted) & 0.037 & \rev{0.260} & \rev{0.119} & \rev{0.158} & 0.035 & \rev{0.289} & \rev{0.229} & 0.093 & \rev{14.2}  \\
 & Jev 1.13 (hosted) & 0.034 & \rev{0.265} & \rev{0.121} & \rev{0.157} & 0.031 & \rev{0.301} & \rev{0.225} & \rev{0.089} & \rev{14.0}  \\
 & MiMo-V2.6-Flash, GJ-v & \rev{0.123} & \rev{0.153} & \rev{0.140} & \rev{0.158} & 0.079 & \rev{0.217} & \rev{0.198} & \rev{0.104} & 18.4  \\
\bottomrule
\end{tabular}}
\end{table*}

\begin{table*}[t]
\centering
\small
\caption{Cost, and whether one-pass scorers select as well as the large LLM
judge (RQ5). \emph{Cost}: median latency per item on one RTX~5090 for local
scorers\rev{, including generated reasoning for GJ and GJ-v}, and billed US\$ per
1{,}000 items for API scorers at October 2026 prices; on MultiPref an item is a
pair scored in both presentation orders. API latency includes the network and
concurrent requests and is not comparable. \emph{Gen.}: generated tokens per
item (HelpSteer2 / MultiPref pair)\rev{; n/r: not recorded for local runs}.
$\Delta Q_{25\%}$: scorer minus MiMo GJ-v, with \rev{unadjusted} 95\% interval
(separate bootstrap run from Table~\ref{tab:paired-refs}\rev{, so intervals can
differ in the third decimal}). $\delta_{\min}$: smallest margin in
$\{0.01,0.02,0.03\}$ at which the scorer is non-inferior (interval lower bound
$>-\delta$)\rev{; margins were not fixed in advance, so this analysis is
exploratory}.}
\label{tab:cost}
\resizebox{\textwidth}{!}{%
\begin{tabular}{@{}l|ccc|cc|cc@{}}
\toprule
 & \multicolumn{3}{c|}{Cost} & \multicolumn{2}{c|}{HelpSteer2} & \multicolumn{2}{c}{MultiPref}  \\
Scorer & HelpSteer2 & MultiPref & Gen. & $\Delta Q_{25\%}$ vs.\ MiMo & $\delta_{\min}$ & $\Delta Q_{25\%}$ vs.\ MiMo & $\delta_{\min}$  \\
\midrule
TDM (JEV-9B) & 87\,ms & 140\,ms & 0 & \rev{+0.017 [$-$0.002, +0.037]} & 0.01 & \rev{$-$0.003 [$-$0.032, +0.021]} & \rev{$>$0.03}  \\
TDM (Kev-4B) & 70\,ms & 174\,ms & 0 & \rev{$-$0.014 [$-$0.036, +0.006]} & $>$0.03 & \rev{+0.001 [$-$0.025, +0.025]} & 0.03  \\
TDM (MiniCPM-Jev) & 115\,ms & 174\,ms & 0 & \rev{$-$0.004 [$-$0.027, +0.017]} & 0.03 & \rev{$-$0.044 [$-$0.074, $-$0.019]} & $>$0.03  \\
TDM (Jev-Omni) & 111\,ms & \rev{229\,ms} & 0 & \rev{+0.021 [+0.001, +0.041]} & 0.01 & \rev{+0.013 [$-$0.011, +0.032]} & \rev{0.02}  \\
\midrule
Qwen3.5-9B BR & 83\,ms & \rev{141\,ms} & 0 & \rev{+0.009 [$-$0.009, +0.027]} & \rev{0.01} & \rev{+0.006 [$-$0.020, +0.029]} & \rev{0.03}  \\
Qwen3.5-4B BR & 60\,ms & 119\,ms & 0 & \rev{+0.019 [$-$0.001, +0.038]} & 0.01 & \rev{+0.003 [$-$0.027, +0.027]} & 0.03  \\
MiniCPM5-2B BR & 49\,ms & 76\,ms & 0 & \rev{$-$0.022 [$-$0.046, $-$0.001]} & $>$0.03 & \rev{$-$0.029 [$-$0.062, $-$0.006]} & $>$0.03  \\
Gemma 4 12B IT BR & 113\,ms & 228\,ms & 0 & \rev{+0.022 [+0.005, +0.043]} & 0.01 & \rev{+0.005 [$-$0.026, +0.028]} & 0.03  \\
\midrule
\rev{Qwen3.5-9B GJ} & \rev{882\,ms} & \rev{965\,ms} & \rev{n/r} & -- & -- & -- & --  \\
\rev{Qwen3.5-4B GJ} & \rev{571\,ms} & \rev{578\,ms} & \rev{n/r} & -- & -- & -- & --  \\
\rev{MiniCPM5-2B GJ} & \rev{259\,ms} & \rev{324\,ms} & \rev{n/r} & -- & -- & -- & --  \\
\rev{Gemma 4 12B IT GJ} & \rev{1323\,ms} & \rev{1654\,ms} & \rev{n/r} & -- & -- & -- & --  \\
\midrule
\rev{Qwen3.5-9B GJ-v} & \rev{692\,ms} & \rev{803\,ms} & \rev{n/r} & -- & -- & -- & --  \\
\rev{Qwen3.5-4B GJ-v} & \rev{365\,ms} & \rev{474\,ms} & \rev{n/r} & -- & -- & -- & --  \\
\rev{MiniCPM5-2B GJ-v} & \rev{123\,ms} & \rev{239\,ms} & \rev{n/r} & -- & -- & -- & --  \\
\rev{Gemma 4 12B IT GJ-v} & \rev{632\,ms} & \rev{1258\,ms} & \rev{n/r} & -- & -- & -- & --  \\
\midrule
Jev 1.14 (hosted) & \$0.04 & \$0.09 & 0 & \rev{+0.028 [+0.010, +0.047]} & 0.01 & \rev{+0.013 [$-$0.016, +0.027]} & 0.02  \\
Jev 1.13 (hosted) & \$0.04 & \$0.09 & 0 & \rev{+0.026 [+0.008, +0.043]} & 0.01 & \rev{+0.018 [$-$0.007, +0.035]} & 0.01  \\
\midrule
MiMo-V2.6-Flash, GJ-v & \$0.19 & \$0.46 & 320 / 753 & \multicolumn{2}{c|}{\rev{reference, $Q_{25\%}=0.822$}} & \multicolumn{2}{c}{reference, $Q_{25\%}=0.777$}  \\
\bottomrule
\end{tabular}}
\end{table*}


\begin{table*}[t]
\centering
\small
\caption{Full results on \textbf{HelpSteer2} (\rev{2{,}921 of the} 3{,}199 test
responses\rev{, those scored by every scorer}; $h_i$ is the share of the 2--6
annotators rating the response $\geq 3$). Rows per backbone are the TDM, BR,
GJ and GJ-v (\rev{see Scorers}). Lower is better for SCE, $|\Delta_\rho|$, ECE
and Brier; higher for $Q_{25\%}$, P@25\% and $\tau_a$.
\emph{SCE$_{\text{iso}}$}: SCE after isotonic regression \rev{on the calibration
split (see Recalibration)}. \emph{ECE (hard)}: ECE against the released label
binarized at 3. \emph{ms/item}: median latency on one RTX~5090, including
generated reasoning; for API rows it includes the network and concurrent
requests and is not comparable. Kev-4B is built on Qwen3.5-4B-Base; its BR, GJ
and GJ-v rows use the post-trained Qwen3.5-4B.}
\label{tab:main-hs2}
\resizebox{\textwidth}{!}{%
\begin{tabular}{@{}ll|ccc|ccc|ccc|ccc|r@{}}
\toprule
 & & \multicolumn{3}{c|}{Faithfulness} & \multicolumn{3}{c|}{$\Delta_\rho$}
 & \multicolumn{3}{c|}{Calibration} & \multicolumn{3}{c|}{Selection \& ranking} & Cost  \\
Backbone & Mode & SCE & SCE$_P$ & SCE$_{\text{iso}}$
 & 10\% & 25\% & 50\%
 & ECE & ECE (hard) & Brier
 & $Q_{25\%}$ & P@25\% & $\tau_a$ & ms/item  \\
\midrule
\multirow{4}{*}{Qwen3.5-9B}
 & TDM (JEV-9B)      & \rev{0.172} & \rev{0.020} & \rev{0.029} & \rev{+0.119} & \rev{+0.146} & \rev{+0.170} & \rev{0.153} & \rev{0.122} & \rev{0.131} & \rev{0.839} & \rev{0.389} & \rev{0.294} & 87  \\
 & BR                & \rev{0.101} & \rev{0.018} & \rev{0.025} & \rev{+0.103} & \rev{+0.129} & \rev{+0.094} & \rev{0.185} & \rev{0.170} & \rev{0.149} & \rev{0.831} & \rev{0.408} & \rev{0.311} & 83  \\
 & GJ                & \rev{0.185} & \rev{0.008} & \rev{0.016} & \rev{+0.167} & \rev{+0.168} & \rev{+0.137} & \rev{0.301} & \rev{0.288} & \rev{0.231} & \rev{0.832} & \rev{0.412} & \rev{0.322} & \rev{882}  \\
 & GJ-v              & \rev{0.181} & \rev{0.020} & \rev{0.025} & \rev{+0.175} & \rev{+0.190} & \rev{+0.179} & \rev{0.296} & \rev{0.278} & \rev{0.218} & \rev{0.810} & \rev{0.393} & \rev{0.300} & 692  \\
\midrule
\multirow{4}{*}{Qwen3.5-4B}
 & TDM (Kev-4B)      & \rev{0.015} & \rev{0.022} & \rev{0.035} & \rev{+0.060} & \rev{+0.043} & \rev{+0.013} & \rev{0.069} & 0.077 & \rev{0.121} & \rev{0.808} & \rev{0.371} & \rev{0.255} & 70  \\
 & BR                & \rev{0.051} & \rev{0.021} & \rev{0.033} & \rev{+0.081} & \rev{+0.071} & \rev{+0.015} & \rev{0.228} & \rev{0.227} & \rev{0.187} & \rev{0.840} & \rev{0.414} & \rev{0.298} & 60  \\
 & GJ                & \rev{0.211} & \rev{0.017} & \rev{0.024} & +0.182 & \rev{+0.179} & \rev{+0.214} & \rev{0.273} & \rev{0.248} & \rev{0.204} & \rev{0.821} & \rev{0.389} & \rev{0.298} & \rev{571}  \\
 & GJ-v              & \rev{0.199} & \rev{0.012} & \rev{0.012} & \rev{+0.199} & \rev{+0.198} & \rev{+0.208} & \rev{0.264} & 0.239 & \rev{0.190} & \rev{0.802} & \rev{0.423} & 0.281 & 365  \\
\midrule
\multirow{4}{*}{MiniCPM5-2B}
 & TDM (MiniCPM-Jev) & \rev{0.261} & \rev{0.023} & \rev{0.034} & \rev{+0.150} & \rev{+0.183} & \rev{+0.236} & \rev{0.260} & \rev{0.231} & \rev{0.190} & \rev{0.817} & \rev{0.295} & \rev{0.166} & 115  \\
 & BR                & \rev{0.144} & \rev{0.024} & \rev{0.033} & +0.158 & \rev{+0.174} & \rev{+0.152} & \rev{0.193} & \rev{0.173} & \rev{0.166} & \rev{0.799} & \rev{0.323} & \rev{0.196} & 49  \\
 & GJ                & \rev{0.240} & \rev{0.016} & \rev{0.028} & \rev{+0.268} & \rev{+0.244} & \rev{+0.245} & \rev{0.261} & \rev{0.242} & \rev{0.207} & \rev{0.756} & \rev{0.351} & \rev{0.215} & 259  \\
 & GJ-v              & \rev{0.233} & \rev{0.026} & \rev{0.028} & \rev{+0.281} & \rev{+0.260} & \rev{+0.252} & \rev{0.267} & \rev{0.247} & \rev{0.201} & \rev{0.740} & \rev{0.351} & \rev{0.193} & 123  \\
\midrule
\multirow{4}{*}{Gemma 4 12B IT}
 & TDM (Jev-Omni)    & 0.116 & \rev{0.021} & \rev{0.029} & \rev{+0.109} & \rev{+0.140} & \rev{+0.100} & \rev{0.234} & \rev{0.223} & \rev{0.181} & \rev{0.843} & \rev{0.416} & 0.330 & 111  \\
 & BR                & \rev{0.177} & \rev{0.016} & \rev{0.023} & \rev{+0.112} & +0.156 & \rev{+0.143} & \rev{0.341} & \rev{0.318} & \rev{0.250} & \rev{0.844} & \rev{0.410} & \rev{0.339} & 113  \\
 & GJ                & \rev{0.190} & 0.005 & \rev{0.013} & \rev{+0.194} & \rev{+0.173} & \rev{+0.196} & \rev{0.295} & \rev{0.274} & \rev{0.215} & \rev{0.827} & \rev{0.432} & \rev{0.345} & 1323  \\
 & GJ-v              & 0.153 & \rev{0.013} & \rev{0.013} & \rev{+0.149} & \rev{+0.177} & \rev{+0.159} & \rev{0.266} & \rev{0.243} & \rev{0.196} & \rev{0.823} & \rev{0.445} & \rev{0.338} & 632  \\
\midrule
\multirow{3}{*}{API only}
 & Jev 1.14 (hosted) & \rev{0.084} & \rev{0.014} & \rev{0.017} & \rev{+0.097} & \rev{+0.124} & \rev{+0.076} & \rev{0.166} & \rev{0.153} & \rev{0.140} & \rev{0.850} & \rev{0.411} & 0.339 & 222  \\
 & Jev 1.13 (hosted) & \rev{0.087} & \rev{0.014} & \rev{0.017} & \rev{+0.097} & \rev{+0.127} & \rev{+0.082} & \rev{0.173} & \rev{0.161} & \rev{0.143} & \rev{0.847} & \rev{0.414} & 0.338 & 203  \\
 & MiMo-V2.6-Flash GJ-v & \rev{0.023} & \rev{0.013} & \rev{0.017} & \rev{+0.029} & \rev{+0.014} & \rev{$-$0.044} & \rev{0.191} & 0.211 & \rev{0.162} & \rev{0.822} & \rev{0.407} & \rev{0.296} & \rev{10714}  \\
\midrule
\multirow{2}{*}{Reference}
 & Constant (base rate) & \rev{0.027} & -- & -- & \rev{+0.027} & \rev{+0.027} & \rev{+0.027} & -- & -- & -- & \rev{0.654} & -- & -- & --  \\
 & Oracle ($\pi_i=h_i$) & 0.000 & -- & -- & +0.000 & +0.000 & +0.000 & -- & -- & -- & 1.000 & -- & -- & --  \\
\bottomrule
\end{tabular}}
\end{table*}

\begin{table*}[t]
\centering
\small
\caption{Full results on \textbf{MultiPref} (\rev{1{,}196 of the} 1{,}202 test
pairs\rev{, those scored by every scorer}; $h_i$ is the share of the four
annotators preferring $a$, ties counted as one half). Columns as in
Table~\ref{tab:main-hs2}. Selection metrics keep the preferred response, with
confidence $\max(\pi_i,1-\pi_i)$; ECE and Brier use $\pi_i=P(a\succ b)$.
\rev{Platt and isotonic maps are fitted on the folded confidence and applied
symmetrically.} \emph{ECE (hard)}: against the majority preference, excluding
the 18\% of pairs without one. \emph{Experts}: SCE with $h_i$ from the two
experts only. \emph{Flip}: percentage of pairs whose preferred response changes
when the presentation order is swapped.}
\label{tab:main-mp}
\resizebox{\textwidth}{!}{%
\begin{tabular}{@{}ll|ccc|ccc|ccc|ccc|cc@{}}
\toprule
 & & \multicolumn{3}{c|}{Faithfulness} & \multicolumn{3}{c|}{$\Delta_\rho$}
 & \multicolumn{3}{c|}{Calibration} & \multicolumn{3}{c|}{Selection \& ranking} & \multicolumn{2}{c}{Robustness}  \\
Backbone & Mode & SCE & SCE$_P$ & SCE$_{\text{iso}}$
 & 10\% & 25\% & 50\%
 & ECE & ECE (hard) & Brier
 & $Q_{25\%}$ & P@25\% & $\tau_a$ & Experts & Flip \%  \\
\midrule
\multirow{4}{*}{Qwen3.5-9B}
 & TDM (JEV-9B)      & \rev{0.168} & \rev{0.004} & \rev{0.015} & +0.146 & +0.188 & \rev{+0.190} & 0.142 & \rev{0.056} & \rev{0.078} & \rev{0.773} & \rev{0.388} & \rev{0.338} & 0.180 & \rev{24.6}  \\
 & BR                & \rev{0.214} & \rev{0.012} & 0.013 & +0.186 & \rev{+0.203} & \rev{+0.227} & \rev{0.187} & \rev{0.090} & \rev{0.094} & \rev{0.783} & \rev{0.418} & \rev{0.353} & \rev{0.224} & \rev{19.8}  \\
 & GJ                & \rev{0.322} & \rev{0.028} & \rev{0.028} & +0.234 & \rev{+0.243} & +0.274 & \rev{0.268} & \rev{0.173} & 0.149 & \rev{0.757} & \rev{0.351} & 0.338 & \rev{0.329} & \rev{20.4}  \\
 & GJ-v              & 0.185 & \rev{0.031} & \rev{0.010} & \rev{+0.207} & \rev{+0.208} & \rev{+0.212} & 0.149 & 0.086 & 0.086 & 0.742 & \rev{0.395} & 0.335 & 0.200 & 21.2  \\
\midrule
\multirow{4}{*}{Qwen3.5-4B}
 & TDM (Kev-4B)      & \rev{0.116} & \rev{0.009} & \rev{0.009} & +0.163 & +0.150 & \rev{+0.135} & \rev{0.085} & \rev{0.039} & 0.064 & 0.778 & \rev{0.405} & \rev{0.359} & \rev{0.132} & \rev{21.2}  \\
 & BR                & \rev{0.249} & \rev{0.005} & 0.009 & +0.200 & +0.219 & \rev{+0.261} & 0.221 & \rev{0.118} & \rev{0.109} & 0.780 & \rev{0.408} & 0.351 & \rev{0.258} & \rev{17.7}  \\
 & GJ                & \rev{0.314} & \rev{0.035} & \rev{0.038} & +0.211 & +0.242 & \rev{+0.279} & 0.260 & \rev{0.171} & 0.142 & 0.758 & \rev{0.361} & 0.334 & \rev{0.319} & \rev{22.7}  \\
 & GJ-v              & \rev{0.189} & \rev{0.022} & \rev{0.006} & \rev{+0.229} & \rev{+0.201} & \rev{+0.214} & \rev{0.156} & \rev{0.098} & 0.087 & \rev{0.753} & \rev{0.395} & \rev{0.325} & \rev{0.195} & 24.2  \\
\midrule
\multirow{4}{*}{MiniCPM5-2B}
 & TDM (MiniCPM-Jev) & \rev{0.136} & \rev{0.019} & \rev{0.017} & +0.186 & \rev{+0.183} & +0.160 & \rev{0.105} & \rev{0.063} & \rev{0.075} & \rev{0.733} & \rev{0.361} & \rev{0.289} & \rev{0.146} & \rev{28.0}  \\
 & BR                & \rev{0.205} & \rev{0.014} & \rev{0.009} & +0.227 & +0.238 & \rev{+0.231} & 0.165 & \rev{0.087} & 0.093 & 0.747 & \rev{0.388} & \rev{0.308} & \rev{0.216} & \rev{29.4}  \\
 & GJ                & 0.313 & \rev{0.007} & \rev{0.015} & \rev{+0.243} & \rev{+0.299} & \rev{+0.309} & 0.236 & \rev{0.155} & 0.138 & \rev{0.701} & \rev{0.304} & \rev{0.290} & 0.322 & 28.3  \\
 & GJ-v              & \rev{0.092} & \rev{0.027} & \rev{0.031} & \rev{+0.213} & \rev{+0.164} & \rev{+0.118} & \rev{0.080} & \rev{0.108} & 0.070 & \rev{0.691} & \rev{0.328} & 0.275 & \rev{0.103} & \rev{31.3}  \\
\midrule
\multirow{4}{*}{Gemma 4 12B IT}
 & TDM (Jev-Omni)    & 0.245 & \rev{0.011} & \rev{0.012} & +0.159 & \rev{+0.208} & \rev{+0.255} & \rev{0.216} & \rev{0.112} & 0.106 & \rev{0.790} & \rev{0.421} & \rev{0.369} & 0.252 & \rev{17.0}  \\
 & BR                & \rev{0.292} & \rev{0.022} & \rev{0.012} & +0.192 & \rev{+0.219} & +0.258 & 0.257 & \rev{0.151} & \rev{0.131} & \rev{0.781} & \rev{0.425} & 0.379 & \rev{0.299} & 16.7  \\
 & GJ                & 0.320 & \rev{0.026} & \rev{0.022} & +0.273 & +0.268 & \rev{+0.284} & 0.277 & \rev{0.173} & 0.147 & 0.732 & \rev{0.338} & \rev{0.332} & \rev{0.328} & \rev{16.1}  \\
 & GJ-v              & \rev{0.183} & \rev{0.013} & \rev{0.013} & \rev{+0.225} & \rev{+0.211} & \rev{+0.205} & \rev{0.152} & 0.075 & 0.081 & \rev{0.769} & \rev{0.428} & 0.374 & \rev{0.187} & \rev{14.4}  \\
\midrule
\multirow{3}{*}{API only}
 & Jev 1.14 (hosted) & \rev{0.179} & \rev{0.030} & \rev{0.016} & \rev{+0.194} & \rev{+0.189} & \rev{+0.197} & \rev{0.155} & \rev{0.068} & 0.079 & \rev{0.790} & \rev{0.425} & \rev{0.369} & \rev{0.181} & \rev{14.2}  \\
 & Jev 1.13 (hosted) & \rev{0.189} & \rev{0.036} & \rev{0.020} & \rev{+0.198} & \rev{+0.191} & \rev{+0.208} & \rev{0.162} & \rev{0.069} & 0.082 & \rev{0.794} & \rev{0.421} & \rev{0.378} & \rev{0.193} & \rev{14.0}  \\
 & MiMo-V2.6-Flash GJ-v & \rev{0.111} & \rev{0.011} & \rev{0.014} & \rev{+0.110} & +0.128 & +0.125 & \rev{0.098} & \rev{0.062} & \rev{0.063} & 0.777 & \rev{0.428} & \rev{0.373} & \rev{0.117} & 18.4  \\
\midrule
\multirow{2}{*}{Reference}
 & Constant (base rate) & \rev{0.001} & -- & -- & \rev{$-$0.001} & \rev{$-$0.001} & \rev{$-$0.001} & -- & -- & -- & \rev{0.601} & -- & -- & -- & --  \\
 & Oracle ($\pi_i=h_i$) & 0.000 & -- & -- & +0.000 & +0.000 & +0.000 & -- & -- & -- & 0.960 & -- & -- & -- & --  \\
\bottomrule
\end{tabular}}
\end{table*}

\begin{table*}[t]
\centering
\small
\caption{Paired comparisons of each TDM with each alternative on its backbone, on
identical test items. Each entry is TDM minus alternative with a two-sided
\rev{unadjusted} 95\% bootstrap interval (1{,}000 resamples of prompts, all items
of a prompt kept together). $^{*}$: \rev{Holm-adjusted $p<0.05$} over the 12
comparisons of each column and dataset (with 1{,}000 resamples the smallest
attainable adjusted $p$ is about 0.012)\rev{; an interval can therefore exclude
zero without an asterisk}. \emph{$\Delta$SCE}: raw SCE; negative means the TDM
is more faithful (RQ1). \emph{$\Delta$SCE$_P$}: after both scorers are
Platt-scaled on the calibration split; a difference that vanishes here is one
of scale (RQ2). \emph{$\Delta Q_{25\%}$}: realized quality of the top 25\%;
positive means the TDM selects better data (RQ3). Platt maps are fitted once
and held fixed while test prompts are resampled. MultiPref uses the pairwise
selection view of Table~\ref{tab:main-mp}.}
\label{tab:paired}
\resizebox{\textwidth}{!}{%
\begin{tabular}{@{}lll|ccc|ccc@{}}
\toprule
 & & & \multicolumn{3}{c|}{HelpSteer2} & \multicolumn{3}{c}{MultiPref}  \\
Backbone & TDM & vs. & $\Delta$SCE & $\Delta$SCE$_P$ & $\Delta Q_{25\%}$ & $\Delta$SCE & $\Delta$SCE$_P$ & $\Delta Q_{25\%}$  \\
\midrule
\multirow{3}{*}{Qwen3.5-9B} & \multirow{3}{*}{JEV-9B}
 & BR   & \rev{+0.071$^{*}$ [+0.061, +0.081]} & \rev{+0.002 [$-$0.005, +0.008]} & \rev{+0.008 [$-$0.010, +0.023]} & \rev{$-$0.046$^{*}$ [$-$0.058, $-$0.036]} & \rev{$-$0.008 [$-$0.016, +0.009]} & \rev{$-$0.010 [$-$0.032, +0.012]}  \\
 &
 & GJ   & \rev{$-$0.013 [$-$0.025, +0.000]} & \rev{+0.012 [+0.001, +0.019]} & \rev{+0.007 [$-$0.013, +0.026]} & \rev{$-$0.154$^{*}$ [$-$0.168, $-$0.140]} & \rev{$-$0.024 [$-$0.033, $-$0.003]} & \rev{+0.016 [$-$0.008, +0.039]}  \\
 &
 & GJ-v & \rev{$-$0.009 [$-$0.020, +0.002]} & \rev{$-$0.001 [$-$0.009, +0.006]} & \rev{+0.029$^{*}$ [+0.012, +0.053]} & \rev{$-$0.017$^{*}$ [$-$0.031, $-$0.003]} & \rev{$-$0.027 [$-$0.037, $-$0.005]} & \rev{+0.031 [+0.000, +0.065]}  \\
\midrule
\multirow{3}{*}{Qwen3.5-4B} & \multirow{3}{*}{Kev-4B}
 & BR   & \rev{$-$0.035$^{*}$ [$-$0.045, $-$0.020]} & +0.000 [$-$0.006, +0.006] & \rev{$-$0.032$^{*}$ [$-$0.050, $-$0.015]} & \rev{$-$0.133$^{*}$ [$-$0.143, $-$0.122]} & \rev{+0.004 [$-$0.005, +0.010]} & \rev{$-$0.002 [$-$0.021, +0.023]}  \\
 &
 & GJ   & \rev{$-$0.196$^{*}$ [$-$0.206, $-$0.182]} & \rev{+0.005 [$-$0.003, +0.013]} & \rev{$-$0.013 [$-$0.034, +0.009]} & \rev{$-$0.198$^{*}$ [$-$0.213, $-$0.183]} & \rev{$-$0.026 [$-$0.036, $-$0.006]} & \rev{+0.020 [+0.000, +0.044]}  \\
 &
 & GJ-v & \rev{$-$0.184$^{*}$ [$-$0.195, $-$0.170]} & \rev{+0.009 [+0.002, +0.016]} & \rev{+0.006 [$-$0.008, +0.037]} & \rev{$-$0.073$^{*}$ [$-$0.085, $-$0.059]} & \rev{$-$0.013 [$-$0.023, $-$0.001]} & \rev{+0.026 [+0.003, +0.058]}  \\
\midrule
\multirow{3}{*}{MiniCPM5-2B} & \multirow{3}{*}{MiniCPM-Jev}
 & BR   & \rev{+0.116$^{*}$ [+0.106, +0.126]} & \rev{$-$0.001 [$-$0.006, +0.004]} & \rev{+0.018 [+0.001, +0.037]} & \rev{$-$0.069$^{*}$ [$-$0.079, $-$0.058]} & \rev{+0.006 [$-$0.005, +0.014]} & \rev{$-$0.015 [$-$0.033, +0.013]}  \\
 &
 & GJ   & \rev{+0.021$^{*}$ [+0.011, +0.030]} & \rev{+0.007 [+0.000, +0.014]} & \rev{+0.062$^{*}$ [+0.041, +0.088]} & \rev{$-$0.177$^{*}$ [$-$0.191, $-$0.163]} & \rev{+0.012 [$-$0.002, +0.022]} & \rev{+0.032 [+0.000, +0.063]}  \\
 &
 & GJ-v & \rev{+0.027$^{*}$ [+0.018, +0.037]} & \rev{$-$0.003 [$-$0.010, +0.005]} & \rev{+0.077$^{*}$ [+0.053, +0.103]} & \rev{+0.044$^{*}$ [+0.029, +0.058]} & \rev{$-$0.008 [$-$0.021, +0.006]} & \rev{+0.041 [+0.008, +0.068]}  \\
\midrule
\multirow{3}{*}{Gemma 4 12B IT} & \multirow{3}{*}{Jev-Omni}
 & BR   & \rev{$-$0.061$^{*}$ [$-$0.068, $-$0.052]} & \rev{+0.005 [+0.000, +0.010]} & \rev{$-$0.001 [$-$0.015, +0.010]} & \rev{$-$0.047$^{*}$ [$-$0.055, $-$0.039]} & \rev{$-$0.011 [$-$0.020, +0.006]} & \rev{+0.008 [$-$0.006, +0.025]}  \\
 &
 & GJ   & \rev{$-$0.074$^{*}$ [$-$0.084, $-$0.065]} & \rev{+0.017 [$-$0.001, +0.023]} & \rev{+0.015 [$-$0.003, +0.032]} & \rev{$-$0.075$^{*}$ [$-$0.085, $-$0.065]} & \rev{$-$0.015 [$-$0.026, +0.004]} & \rev{+0.058$^{*}$ [+0.033, +0.086]}  \\
 &
 & GJ-v & $-$0.037$^{*}$ [$-$0.045, $-$0.028] & \rev{+0.009 [$-$0.005, +0.017]} & \rev{+0.019$^{*}$ [+0.006, +0.040]} & \rev{+0.062$^{*}$ [+0.051, +0.072]} & \rev{$-$0.002 [$-$0.013, +0.011]} & \rev{+0.020 [$-$0.006, +0.042]}  \\
\bottomrule
\end{tabular}}
\end{table*}

\begin{table*}[t]
\centering
\small
\caption{Comparisons with the API-only references, which have no matched backbone.
Each entry is the first scorer minus the second on identical test items, with
a two-sided \rev{unadjusted} 95\% bootstrap interval over prompts. $^{*}$:
\rev{Holm-adjusted $p<0.05$} over the 15 comparisons of each column and
dataset. Columns as in Table~\ref{tab:paired}: negative $\Delta$SCE means the
first scorer is more faithful; positive $\Delta Q_{25\%}$ means it selects
better data. Hosted Jev: \texttt{jev-1.14-20261014} and
\texttt{jev-1.13-20260917} (JEV-9B's teacher). MiMo-V2.6-Flash (309B total,
15B active parameters) is run in GJ-v mode with the same prompt as the open
GJ-v and native thinking off.}
\label{tab:paired-refs}
\resizebox{\textwidth}{!}{%
\begin{tabular}{@{}ll|ccc|ccc@{}}
\toprule
 & & \multicolumn{3}{c|}{HelpSteer2} & \multicolumn{3}{c}{MultiPref}  \\
Scorer & vs. & $\Delta$SCE & $\Delta$SCE$_P$ & $\Delta Q_{25\%}$ & $\Delta$SCE & $\Delta$SCE$_P$ & $\Delta Q_{25\%}$  \\
\midrule
\multicolumn{8}{@{}l}{\emph{open TDM vs hosted Jev}} \\
JEV-9B & Jev 1.14 (hosted) & \rev{+0.088$^{*}$ [+0.077, +0.099]} & \rev{+0.005 [$-$0.006, +0.014]} & \rev{$-$0.011 [$-$0.030, +0.005]} & \rev{$-$0.011 [$-$0.022, +0.001]} & \rev{$-$0.026 [$-$0.032, $-$0.005]} & \rev{$-$0.016 [$-$0.037, +0.011]}  \\
Kev-4B & Jev 1.14 (hosted) & \rev{$-$0.069$^{*}$ [$-$0.079, $-$0.055]} & \rev{+0.008 [$-$0.004, +0.017]} & \rev{$-$0.042$^{*}$ [$-$0.061, $-$0.022]} & \rev{$-$0.063$^{*}$ [$-$0.075, $-$0.051]} & \rev{$-$0.021 [$-$0.030, $-$0.004]} & \rev{$-$0.012 [$-$0.031, +0.019]}  \\
MiniCPM-Jev & Jev 1.14 (hosted) & \rev{+0.176$^{*}$ [+0.164, +0.189]} & \rev{+0.009 [$-$0.002, +0.018]} & \rev{$-$0.032 [$-$0.053, $-$0.013]} & \rev{$-$0.042$^{*}$ [$-$0.056, $-$0.029]} & \rev{$-$0.011 [$-$0.022, +0.003]} & \rev{$-$0.057$^{*}$ [$-$0.078, $-$0.027]}  \\
Jev-Omni & Jev 1.14 (hosted) & \rev{+0.032$^{*}$ [+0.022, +0.042]} & \rev{+0.007 [$-$0.006, +0.017]} & \rev{$-$0.007 [$-$0.023, +0.010]} & \rev{+0.066$^{*}$ [+0.058, +0.076]} & \rev{$-$0.019 [$-$0.028, $-$0.004]} & \rev{+0.000 [$-$0.015, +0.022]}  \\
\midrule
\multicolumn{8}{@{}l}{\emph{distilled vs teacher}} \\
JEV-9B & Jev 1.13 (hosted) & \rev{+0.085$^{*}$ [+0.075, +0.097]} & \rev{+0.005 [$-$0.007, +0.014]} & \rev{$-$0.008 [$-$0.027, +0.008]} & \rev{$-$0.021$^{*}$ [$-$0.034, $-$0.009]} & \rev{$-$0.032$^{*}$ [$-$0.039, $-$0.013]} & \rev{$-$0.021 [$-$0.043, +0.002]}  \\
\midrule
\multicolumn{8}{@{}l}{\emph{Jev versions}} \\
Jev 1.14 (hosted) & Jev 1.13 (hosted) & $-$0.002 [$-$0.006, +0.001] & \rev{+0.000 [$-$0.003, +0.002]} & \rev{+0.002 [$-$0.006, +0.012]} & $-$0.010$^{*}$ [$-$0.014, $-$0.007] & \rev{$-$0.006 [$-$0.012, $-$0.001]} & \rev{$-$0.005 [$-$0.019, +0.005]}  \\
\midrule
\multicolumn{8}{@{}l}{\emph{large LLM vs hosted Jev}} \\
MiMo-V2.6-Flash GJ-v & Jev 1.14 (hosted) & \rev{$-$0.061$^{*}$ [$-$0.079, $-$0.042]} & \rev{$-$0.001 [$-$0.005, +0.003]} & $-$0.028$^{*}$ [$-$0.045, $-$0.011] & $-$0.067$^{*}$ [$-$0.077, $-$0.057] & \rev{$-$0.019$^{*}$ [$-$0.026, $-$0.009]} & \rev{$-$0.013 [$-$0.029, +0.014]}  \\
\midrule
\multicolumn{8}{@{}l}{\emph{large LLM vs open TDM}} \\
MiMo-V2.6-Flash GJ-v & JEV-9B & \rev{$-$0.149$^{*}$ [$-$0.166, $-$0.129]} & \rev{$-$0.006 [$-$0.016, +0.005]} & \rev{$-$0.017 [$-$0.035, +0.005]} & \rev{$-$0.056$^{*}$ [$-$0.069, $-$0.044]} & \rev{+0.006 [$-$0.008, +0.015]} & \rev{+0.003 [$-$0.020, +0.030]}  \\
MiMo-V2.6-Flash GJ-v & Kev-4B & \rev{+0.008 [$-$0.009, +0.020]} & \rev{$-$0.008 [$-$0.018, +0.002]} & \rev{+0.014 [$-$0.005, +0.035]} & \rev{$-$0.005 [$-$0.018, +0.009]} & \rev{+0.001 [$-$0.009, +0.014]} & \rev{$-$0.001 [$-$0.029, +0.028]}  \\
MiMo-V2.6-Flash GJ-v & MiniCPM-Jev & \rev{$-$0.237$^{*}$ [$-$0.255, $-$0.217]} & \rev{$-$0.010 [$-$0.021, +0.001]} & \rev{+0.004 [$-$0.018, +0.027]} & \rev{$-$0.025$^{*}$ [$-$0.041, $-$0.010]} & \rev{$-$0.008 [$-$0.022, +0.006]} & \rev{+0.044$^{*}$ [+0.017, +0.074]}  \\
MiMo-V2.6-Flash GJ-v & Jev-Omni & \rev{$-$0.093$^{*}$ [$-$0.112, $-$0.073]} & \rev{$-$0.008 [$-$0.020, +0.005]} & \rev{$-$0.021 [$-$0.040, $-$0.002]} & \rev{$-$0.134$^{*}$ [$-$0.144, $-$0.122]} & \rev{+0.000 [$-$0.010, +0.011]} & \rev{$-$0.013 [$-$0.035, +0.011]}  \\
\midrule
\multicolumn{8}{@{}l}{\emph{large LLM vs small GJ-v}} \\
MiMo-V2.6-Flash GJ-v & Qwen3.5-9B GJ-v & \rev{$-$0.158$^{*}$ [$-$0.177, $-$0.136]} & \rev{$-$0.007 [$-$0.017, +0.001]} & \rev{+0.012 [$-$0.003, +0.038]} & \rev{$-$0.074$^{*}$ [$-$0.088, $-$0.060]} & \rev{$-$0.020$^{*}$ [$-$0.031, $-$0.007]} & \rev{+0.034 [+0.010, +0.068]}  \\
MiMo-V2.6-Flash GJ-v & Qwen3.5-4B GJ-v & \rev{$-$0.176$^{*}$ [$-$0.193, $-$0.157]} & \rev{+0.001 [$-$0.009, +0.009]} & \rev{+0.020 [+0.007, +0.053]} & \rev{$-$0.077$^{*}$ [$-$0.090, $-$0.064]} & \rev{$-$0.011 [$-$0.021, +0.000]} & \rev{+0.024 [+0.006, +0.059]}  \\
MiMo-V2.6-Flash GJ-v & MiniCPM5-2B GJ-v & \rev{$-$0.210$^{*}$ [$-$0.229, $-$0.188]} & \rev{$-$0.013 [$-$0.022, +0.000]} & \rev{+0.082$^{*}$ [+0.053, +0.106]} & \rev{+0.019 [+0.002, +0.037]} & \rev{$-$0.017 [$-$0.029, +0.000]} & \rev{+0.085$^{*}$ [+0.050, +0.115]}  \\
MiMo-V2.6-Flash GJ-v & Gemma 4 12B IT GJ-v & \rev{$-$0.130$^{*}$ [$-$0.149, $-$0.109]} & \rev{+0.001 [$-$0.006, +0.006]} & \rev{$-$0.002 [$-$0.019, +0.020]} & \rev{$-$0.072$^{*}$ [$-$0.083, $-$0.061]} & \rev{$-$0.002 [$-$0.011, +0.010]} & \rev{+0.008 [$-$0.015, +0.034]}  \\
\bottomrule
\end{tabular}}
\end{table*}

\begin{table*}[t]
\centering
\small
\caption{\rev{Signed gaps (claimed minus realized quality; positive means
overstated). $\Delta_{25\%}$ and $\Delta_{25\%}^{\mathrm{P}}$: the same top 25\%
of test items before and after Platt scaling (the map preserves the order, so
the selected subset is fixed). U$^{\mathrm{P}}$, C$^{\mathrm{P}}$: mean gap on
unanimous and contested items after Platt scaling fitted on all calibration
items.}}
\label{tab:signed}
\resizebox{\textwidth}{!}{%
\begin{tabular}{@{}ll|cccc|cccc@{}}
\toprule
 & & \multicolumn{4}{c|}{HelpSteer2} & \multicolumn{4}{c}{MultiPref} \\
Backbone & Scorer & $\Delta_{25\%}$ & $\Delta_{25\%}^{\mathrm{P}}$ & U$^{\mathrm{P}}$ & C$^{\mathrm{P}}$ & $\Delta_{25\%}$ & $\Delta_{25\%}^{\mathrm{P}}$ & U$^{\mathrm{P}}$ & C$^{\mathrm{P}}$ \\
\midrule
\multirow{4}{*}{Qwen3.5-9B} & TDM (JEV-9B) & +0.146 & +0.019 & $-$0.102 & +0.130 & +0.188 & +0.011 & $-$0.145 & +0.066 \\
 & BR & +0.129 & +0.029 & $-$0.097 & +0.118 & +0.203 & $-$0.020 & $-$0.218 & +0.070 \\
 & GJ & +0.168 & $-$0.005 & $-$0.090 & +0.124 & +0.243 & $-$0.071 & $-$0.276 & +0.070 \\
 & GJ-v & +0.190 & +0.039 & $-$0.094 & +0.137 & +0.208 & $-$0.044 & $-$0.207 & +0.057 \\
\midrule
\multirow{4}{*}{Qwen3.5-4B} & TDM (Kev-4B) & +0.043 & +0.013 & $-$0.100 & +0.149 & +0.150 & +0.015 & $-$0.185 & +0.055 \\
 & BR & +0.071 & $-$0.002 & $-$0.093 & +0.138 & +0.219 & $-$0.007 & $-$0.199 & +0.071 \\
 & GJ & +0.179 & $-$0.008 & $-$0.092 & +0.125 & +0.242 & $-$0.069 & $-$0.282 & +0.052 \\
 & GJ-v & +0.198 & +0.009 & $-$0.094 & +0.133 & +0.201 & $-$0.054 & $-$0.234 & +0.074 \\
\midrule
\multirow{4}{*}{MiniCPM5-2B} & TDM (MiniCPM-Jev) & +0.183 & $-$0.002 & $-$0.107 & +0.142 & +0.183 & $-$0.012 & $-$0.199 & +0.060 \\
 & BR & +0.174 & +0.007 & $-$0.104 & +0.161 & +0.238 & $-$0.002 & $-$0.177 & +0.063 \\
 & GJ & +0.244 & +0.019 & $-$0.103 & +0.147 & +0.299 & $-$0.018 & $-$0.186 & +0.071 \\
 & GJ-v & +0.260 & +0.046 & $-$0.101 & +0.160 & +0.164 & $-$0.018 & $-$0.254 & +0.061 \\
\midrule
\multirow{4}{*}{Gemma 4 12B IT} & TDM (Jev-Omni) & +0.140 & +0.029 & $-$0.082 & +0.120 & +0.208 & $-$0.037 & $-$0.211 & +0.093 \\
 & BR & +0.156 & +0.026 & $-$0.083 & +0.112 & +0.219 & $-$0.037 & $-$0.243 & +0.075 \\
 & GJ & +0.173 & +0.002 & $-$0.092 & +0.109 & +0.268 & $-$0.032 & $-$0.283 & +0.077 \\
 & GJ-v & +0.177 & +0.036 & $-$0.085 & +0.116 & +0.211 & $-$0.057 & $-$0.253 & +0.090 \\
\midrule
\multirow{3}{*}{API only} & Jev 1.14 (hosted) & +0.124 & $-$0.005 & $-$0.095 & +0.131 & +0.189 & $-$0.055 & $-$0.239 & +0.076 \\
 & Jev 1.13 (hosted) & +0.127 & $-$0.006 & $-$0.097 & +0.131 & +0.191 & $-$0.050 & $-$0.243 & +0.064 \\
 & MiMo-V2.6-Flash, GJ-v & +0.014 & $-$0.027 & $-$0.098 & +0.150 & +0.128 & +0.001 & $-$0.185 & +0.062 \\
\bottomrule
\end{tabular}}
\end{table*}
\begin{table*}[t]
\centering
\small
\caption{\rev{Selection at one operating threshold, $\tau=0.8$: share of test items
kept (\%), claimed quality $\widehat{Q}$, realized quality $Q$ and signed gap
$\Delta$. On MultiPref the threshold applies to the folded confidence.}}
\label{tab:threshold}
\resizebox{\textwidth}{!}{%
\begin{tabular}{@{}ll|cccc|cccc@{}}
\toprule
 & & \multicolumn{4}{c|}{HelpSteer2} & \multicolumn{4}{c}{MultiPref} \\
Backbone & Scorer & kept (\%) & $\widehat{Q}$ & $Q$ & $\Delta$ & kept (\%) & $\widehat{Q}$ & $Q$ & $\Delta$ \\
\midrule
\multirow{4}{*}{Qwen3.5-9B} & TDM (JEV-9B) & 64 & 0.935 & 0.756 & +0.179 & 47 & 0.915 & 0.724 & +0.191 \\
 & BR & 38 & 0.927 & 0.807 & +0.120 & 61 & 0.934 & 0.703 & +0.231 \\
 & GJ & 43 & 0.999 & 0.810 & +0.189 & 79 & 1.000 & 0.667 & +0.332 \\
 & GJ-v & 50 & 0.965 & 0.785 & +0.180 & 58 & 0.901 & 0.694 & +0.207 \\
\midrule
\multirow{4}{*}{Qwen3.5-4B} & TDM (Kev-4B) & 22 & 0.861 & 0.814 & +0.047 & 37 & 0.899 & 0.752 & +0.147 \\
 & BR & 28 & 0.901 & 0.832 & +0.069 & 69 & 0.956 & 0.691 & +0.265 \\
 & GJ & 50 & 0.999 & 0.785 & +0.214 & 77 & 0.999 & 0.674 & +0.325 \\
 & GJ-v & 58 & 0.971 & 0.772 & +0.199 & 58 & 0.908 & 0.699 & +0.208 \\
\midrule
\multirow{4}{*}{MiniCPM5-2B} & TDM (MiniCPM-Jev) & 75 & 0.982 & 0.715 & +0.267 & 34 & 0.892 & 0.718 & +0.174 \\
 & BR & 42 & 0.931 & 0.760 & +0.171 & 52 & 0.933 & 0.705 & +0.228 \\
 & GJ & 56 & 0.999 & 0.750 & +0.250 & 72 & 0.999 & 0.673 & +0.326 \\
 & GJ-v & 63 & 0.972 & 0.739 & +0.233 & 27 & 0.852 & 0.695 & +0.157 \\
\midrule
\multirow{4}{*}{Gemma 4 12B IT} & TDM (Jev-Omni) & 40 & 0.952 & 0.821 & +0.131 & 70 & 0.955 & 0.692 & +0.263 \\
 & BR & 45 & 0.987 & 0.805 & +0.182 & 81 & 0.983 & 0.679 & +0.304 \\
 & GJ & 51 & 0.995 & 0.803 & +0.192 & 84 & 0.999 & 0.673 & +0.326 \\
 & GJ-v & 54 & 0.950 & 0.798 & +0.152 & 62 & 0.912 & 0.710 & +0.202 \\
\midrule
\multirow{3}{*}{API only} & Jev 1.14 (hosted) & 37 & 0.935 & 0.830 & +0.104 & 54 & 0.923 & 0.723 & +0.200 \\
 & Jev 1.13 (hosted) & 38 & 0.935 & 0.829 & +0.106 & 57 & 0.929 & 0.722 & +0.206 \\
 & MiMo-V2.6-Flash, GJ-v & 18 & 0.858 & 0.844 & +0.015 & 40 & 0.875 & 0.749 & +0.126 \\
\bottomrule
\end{tabular}}
\end{table*}

\begin{table*}[t]
\centering
\small
\caption{How many labels recalibration needs. Each cell is the test-split SCE after
Platt scaling fitted on $n$ randomly drawn calibration items, averaged over
20 draws; ``all'' is the whole calibration split (one fit; HelpSteer2: 800
items, MultiPref: 298 pairs). $n=0$ is the raw scorer. The constant
base-rate scorer has SCE \rev{$0.027$} (HelpSteer2) and \rev{$0.001$} (MultiPref).
\rev{Platt scaling is monotone and, on MultiPref, symmetric, so it does not
change which items are selected.}}
\label{tab:labels}
\resizebox{\textwidth}{!}{%
\begin{tabular}{@{}ll|cccccc|cccccc@{}}
\toprule
 & & \multicolumn{6}{c|}{HelpSteer2: calibration labels $n$} & \multicolumn{6}{c}{MultiPref: calibration pairs $n$}  \\
Backbone & Mode & 0 & 25 & 50 & 100 & 200 & all & 0 & 25 & 50 & 100 & 200 & all  \\
\midrule
\multirow{4}{*}{Qwen3.5-9B}
 & TDM (JEV-9B)      & \rev{0.172} & \rev{0.065} & \rev{0.039} & \rev{0.032} & 0.021 & \rev{0.020} & \rev{0.168} & \rev{0.046} & \rev{0.029} & \rev{0.019} & 0.009 & \rev{0.004}  \\
 & BR                & \rev{0.101} & \rev{0.068} & 0.043 & \rev{0.040} & \rev{0.017} & \rev{0.018} & \rev{0.214} & \rev{0.034} & \rev{0.033} & \rev{0.016} & \rev{0.013} & \rev{0.012}  \\
 & GJ                & \rev{0.185} & \rev{0.051} & \rev{0.026} & \rev{0.031} & \rev{0.017} & \rev{0.008} & \rev{0.322} & \rev{0.044} & \rev{0.040} & \rev{0.029} & \rev{0.029} & \rev{0.028}  \\
 & GJ-v              & \rev{0.181} & \rev{0.061} & \rev{0.045} & \rev{0.034} & \rev{0.031} & \rev{0.020} & 0.185 & \rev{0.037} & \rev{0.036} & \rev{0.030} & \rev{0.027} & \rev{0.031}  \\
\midrule
\multirow{4}{*}{Qwen3.5-4B}
 & TDM (Kev-4B)      & \rev{0.015} & \rev{0.067} & \rev{0.037} & \rev{0.034} & \rev{0.020} & \rev{0.022} & \rev{0.116} & \rev{0.046} & \rev{0.030} & 0.022 & 0.011 & \rev{0.009}  \\
 & BR                & \rev{0.051} & \rev{0.078} & 0.042 & \rev{0.035} & 0.026 & \rev{0.021} & \rev{0.249} & \rev{0.049} & \rev{0.032} & \rev{0.019} & \rev{0.012} & \rev{0.005}  \\
 & GJ                & \rev{0.211} & \rev{0.076} & \rev{0.041} & \rev{0.024} & \rev{0.023} & \rev{0.017} & \rev{0.314} & \rev{0.036} & \rev{0.032} & \rev{0.033} & \rev{0.036} & \rev{0.035}  \\
 & GJ-v              & \rev{0.199} & \rev{0.078} & \rev{0.041} & \rev{0.030} & \rev{0.024} & \rev{0.012} & \rev{0.189} & \rev{0.045} & \rev{0.033} & 0.034 & \rev{0.021} & \rev{0.022}  \\
\midrule
\multirow{4}{*}{MiniCPM5-2B}
 & TDM (MiniCPM-Jev) & \rev{0.261} & \rev{0.068} & \rev{0.044} & \rev{0.030} & \rev{0.026} & \rev{0.023} & \rev{0.136} & \rev{0.054} & \rev{0.031} & \rev{0.017} & \rev{0.017} & \rev{0.019}  \\
 & BR                & \rev{0.144} & \rev{0.047} & \rev{0.039} & \rev{0.030} & \rev{0.032} & \rev{0.024} & \rev{0.205} & \rev{0.042} & \rev{0.028} & \rev{0.020} & \rev{0.019} & \rev{0.014}  \\
 & GJ                & \rev{0.240} & \rev{0.072} & \rev{0.058} & \rev{0.034} & \rev{0.016} & \rev{0.016} & 0.313 & \rev{0.030} & \rev{0.030} & \rev{0.019} & \rev{0.011} & \rev{0.007}  \\
 & GJ-v              & \rev{0.233} & \rev{0.052} & \rev{0.046} & \rev{0.036} & \rev{0.024} & \rev{0.026} & \rev{0.092} & \rev{0.050} & \rev{0.037} & \rev{0.030} & \rev{0.027} & \rev{0.027}  \\
\midrule
\multirow{4}{*}{Gemma 4 12B IT}
 & TDM (Jev-Omni)    & 0.116 & \rev{0.068} & \rev{0.026} & \rev{0.029} & \rev{0.025} & \rev{0.021} & 0.245 & \rev{0.047} & \rev{0.034} & \rev{0.018} & \rev{0.013} & \rev{0.011}  \\
 & BR                & \rev{0.177} & 0.057 & \rev{0.044} & \rev{0.025} & \rev{0.026} & \rev{0.016} & \rev{0.292} & \rev{0.047} & \rev{0.041} & \rev{0.027} & \rev{0.025} & \rev{0.022}  \\
 & GJ                & \rev{0.190} & \rev{0.051} & \rev{0.026} & \rev{0.027} & \rev{0.022} & 0.005 & 0.320 & \rev{0.052} & \rev{0.031} & \rev{0.025} & \rev{0.024} & \rev{0.026}  \\
 & GJ-v              & 0.153 & \rev{0.053} & \rev{0.040} & \rev{0.029} & \rev{0.026} & \rev{0.013} & \rev{0.183} & \rev{0.054} & \rev{0.040} & \rev{0.025} & \rev{0.016} & \rev{0.013}  \\
\midrule
\multirow{3}{*}{API only}
 & Jev 1.14 (hosted) & \rev{0.084} & \rev{0.061} & \rev{0.042} & \rev{0.028} & \rev{0.022} & \rev{0.014} & \rev{0.179} & \rev{0.042} & \rev{0.035} & 0.033 & 0.028 & \rev{0.030}  \\
 & Jev 1.13 (hosted) & \rev{0.087} & \rev{0.058} & \rev{0.034} & \rev{0.027} & \rev{0.021} & \rev{0.014} & \rev{0.189} & \rev{0.051} & \rev{0.044} & \rev{0.036} & \rev{0.037} & \rev{0.036}  \\
 & MiMo-V2.6-Flash GJ-v & \rev{0.023} & \rev{0.052} & \rev{0.041} & \rev{0.034} & 0.021 & \rev{0.013} & \rev{0.111} & \rev{0.038} & \rev{0.031} & \rev{0.019} & \rev{0.012} & \rev{0.011}  \\
\bottomrule
\end{tabular}}
\end{table*}

\end{document}